\pdfoutput=1
\documentclass[letterpaper]{article}%
\usepackage{aaai2027}%
\usepackage[hyphens]{url}%
\usepackage{graphicx}%
\usepackage{natbib}%
\usepackage{caption}%
\DeclareCaptionStyle{ruled}{labelfont=normalfont,labelsep=colon,strut=off}%
\usepackage{amsmath,amssymb}
\usepackage{booktabs}
\usepackage{array}
\usepackage{multirow}
\usepackage{xcolor}
\usepackage{enumitem}

\newcommand{\stormdesk}{StormDesk}
\newcommand{\kt}{\,kt}
\newcommand{\mb}[2]{#1$_{\,#2}$}
\newcommand{\pd}[2]{\begin{tabular}[t]{@{}c@{}}#1\\[-2pt]{\scriptsize[#2]}\end{tabular}}
\newcommand{\eqv}{$^{\mathrm{eq}}$}

\title{How Much Usable Scientific Knowledge Do Zero-Shot LLMs Bring?\\A Controlled Evaluation Protocol Applied to Tropical Cyclones}
\author{
    Xiaoning Yu,
    Lei Liu\corresponding,
    Wuyang Zhang,
    Jiahui Huang,
    Bin Li
}
\affiliations{
    University of Science and Technology of China, Hefei, China\\
    xiaoningyu@mail.ustc.edu.cn, liulei13@ustc.edu.cn
}

\begin{document}

\maketitle

\begin{abstract}
Large language model (LLM) agents now sit inside scientific workflows, where they weigh tool outputs and decide which evidence to trust, yet most evaluations use baselines too weak to show what the language model itself contributes. We introduce a controlled evaluation protocol to measure how much usable scientific knowledge a zero-shot LLM brings beyond its tools. Every policy reads the same tool briefing, acts inside one bounded contract, and is evaluated on a frozen test set against static, regime-conditioned, and supervised baselines built from the same inputs. We apply it to tropical cyclone forecasting on 1{,}433 cycles from two held-out seasons. We find that safety comes from the contract, not the language model. Without it, 43--45\% of freely generated positions land more than 2{,}000\,km off track. Inside it, zero-shot LLMs from 7B to 120B, including a reasoning model, add no measurable skill over static combinations, and decisive prompting makes them worse. Fine-tuning the same model on prior seasons matches the supervised baseline, so case-specific skill comes from supervision, not from the zero-shot LLM. We release the briefings, reference baselines, test manifest, and code as a tropical cyclone testbed and a reusable protocol for scientific LLM agents.
\end{abstract}

\begin{links}
    \link{Code}{https://github.com/USTC-AI4EEE/StormDesk}
\end{links}

\section{Introduction}

LLM agents that reason over scientific tools have shown promise in chemistry, biology, laboratory design, and weather science \citep{bran2024chemcrow,boiko2023coscientist,swanson2025virtuallab,varambally2025zephyrus,jiang2025ewe,chen2025agentcaster}. Because these agents write fluent domain explanations and invoke strong tools, tool quality or interface guardrails are easily mistaken for scientific understanding, and strong performance may simply come from following the best tool. Most evaluations compare an agent against weak references or no baseline at all, and thus cannot answer a basic question: \emph{beyond the tools it invokes, how much usable scientific knowledge does a zero-shot LLM actually bring?} Even an agent that beats a fixed combination of tools leaves open whether the gain reflects zero-shot domain knowledge or could be learned from the same inputs by supervision.

\begin{figure*}[t]
\centering
\includegraphics[width=0.93\textwidth]{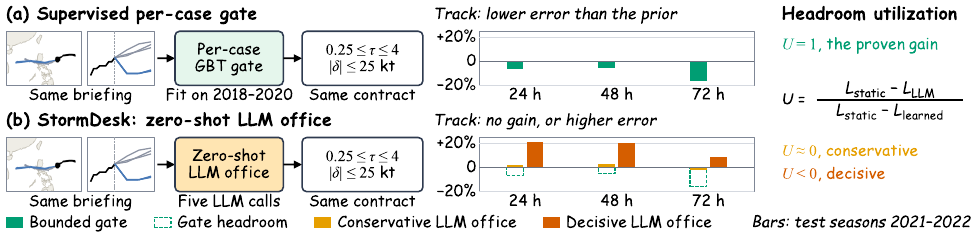}
\caption{The controlled evaluation protocol, illustrated on tropical cyclone track forecasting. Deterministic tools compute one shared briefing, and every policy acts on it through one bounded contract. A bounded supervised gate fit in the same action space establishes how much adaptive headroom exists. Paired error differences, summarized by the headroom utilization $U$ of Eq.~\ref{eq:headroom}, measure how much usable scientific knowledge each LLM policy brings.}
\label{fig:overview}
\end{figure*}

We propose a controlled protocol for scientific workflows in which an agent combines structured tool outputs (\textbf{Figure~\ref{fig:overview}}). Every policy, with or without an LLM, reads the same tool outputs and acts through one bounded safety contract. All policies are scored on one fixed sample, a frozen \emph{analysis manifest}, with primary comparisons and equivalence margins fixed beforehand. Instead of one weak baseline, a ladder of references climbs from fixed weights and regime tables to a supervised model fit in the same action space. Paired error differences are the primary evidence, and a normalized score, the \emph{headroom utilization}, summarizes how much of the learnable gain a policy captures for target $y$ at lead $\ell$,
\begin{equation}
U_{y,\ell} \;=\; \frac{L^{\text{static}}_{y,\ell}-L^{\text{policy}}_{y,\ell}}{L^{\text{static}}_{y,\ell}-L^{\text{learned}}_{y,\ell}},
\label{eq:headroom}
\end{equation}
where $L^{\text{static}}_{y,\ell}$ and $L^{\text{learned}}_{y,\ell}$ are the errors of the fixed-weight and supervised baselines under the same contract. $U_{y,\ell}=1$ means the policy realizes the full learnable gain, and $U_{y,\ell}\le 0$ means it adds none.

We test the protocol on tropical cyclone (TC) forecasting, a high-stakes task with clear ground truth and conflicting tools. AI weather prediction (AIWP) models accurately forecast TC \emph{track} \citep{bi2023pangu,chen2023fengwu,demaria2025evaluation} but underpredict intensity by 20--30\kt{} \citep{demaria2025evaluation,bonavita2024limitations}, whereas statistical--dynamical methods show the opposite profile. Operational centers and emerging TC agents blend both via static weights plus case-by-case judgment \citep{goerss2000consensus,choy2026operational,dueben2026ml}. To measure what a zero-shot LLM adds to this judgment, we build \stormdesk{}, a virtual forecast office evaluated against the full reference ladder.

We find that zero-shot LLMs do not turn fluent meteorological explanations into usable quantitative skill.
\textbf{(1)} Safety comes from the contract. Asked directly for numbers, the LLM drops hemisphere signs and puts 43--45\% of positions more than 2{,}000\,km off track, and corrected free-form interfaces still trail the static prior.
\textbf{(2)} Inside the contract, the 14B office and an equal-budget self-refining single agent are both statistically \emph{equivalent} to the static prior on track, so multi-agent roles add no skill.
\textbf{(3)} A supervised gate shows that real headroom exists inside the same bounds: a basin static table captures most of the 24--48\,h gain, and per-case skill emerges at 72\,h (Figure~\ref{fig:ladder}). Every zero-shot backbone from 7B to 120B misses both levels, and decisive prompting or a reasoning model raises error (Figure~\ref{fig:headroom}), whereas LoRA fine-tuning the same 14B model on prior seasons, with the same briefing and contract, matches the gate.
\textbf{(4)} The LLM's other roles also lose to matched references: logistic regression beats its rapid-intensification (RI) probabilities, a learned auditor beats the LLM auditor, and the office degrades a stronger supervised intensity prior.

This paper makes three contributions.
\begin{itemize}[leftmargin=1.4em,itemsep=1pt,parsep=0pt,topsep=3pt]
\item \textbf{A general evaluation protocol for scientific LLM agents.} We pair a shared briefing, a bounded contract, a reference ladder, and pre-specified equivalence tests in a domain-agnostic protocol that measures how much usable scientific knowledge an LLM brings beyond its tools.
\item \textbf{A controlled study of tropical cyclone forecasting.} Across 1{,}433 cycles from 180 storms, zero-shot LLMs from 7B to 120B quote domain physics fluently yet add no case-specific skill, whereas LoRA fine-tuning on the same briefing matches the supervised gate.
\item \textbf{A reusable blueprint and open testbed.} We release \stormdesk{}'s briefings, contracts, reference ladder, frozen manifest, and code as a TC benchmark and an evaluation template for other scientific fields.
\end{itemize}

\section{Related Work}

\paragraph{Evaluating LLM agents in science and forecasting.}
Controlled time-series studies find that pretrained LLMs rarely beat simple neural or statistical baselines \citep{yu2025stnet} once inputs are fixed \citep{tan2024language}, while agents like FLAIRR-TS iteratively retrieve and refine predictions on raw series \citep{jalori2025flairr}. Weather agents write code, diagnose extremes, run pipelines, or draft reports \citep{varambally2025zephyrus,jiang2025ewe,kim2025climateagent,chen2025agentcaster,sukhorukov2025hierarchical,peng2025typhoonrag,li2025typhoformer}, but rarely isolate what the LLM adds over its tools. Multi-agent debate \citep{du2024debate} and single-agent self-refinement \citep{madaan2023selfrefine} offer competing explanations of why an agent might help, so we compare both at equal call budgets to separate roles from compute. Our supervised reference builds on feature-based ensemble weighting \citep{monteromanso2020fforma,cerqueira2017dynamic} to measure the case-by-case gain the same inputs allow. Finally, we adapt the Virtual Lab office design \citep{swanson2025virtuallab} inside a strict numeric contract, so every decision traces to the tools, the contract, or the LLM.

\paragraph{Tropical cyclone forecasting as a scientific testbed.}
TC forecasting tests scientific adjudication because its guidance families have opposite strengths. AIWP models match operational track skill \citep{bi2023pangu,lam2023graphcast,lang2024aifs,price2025gencast}, and centers already blend them statically \citep{choy2026operational}. Yet tracker-derived AIWP intensities carry a large negative bias from resolution smoothing \citep{bonavita2024limitations} and reanalysis label bias \citep{bourdin2022intercomparison,dulac2024era5,demaria2025evaluation}. Accurate intensity and RI forecasts therefore rely on statistical--dynamical aids \citep{demaria1994ships,demaria2009lgem,kaplan2010ri} or dedicated wind post-processing \citep{gomez2026tcbench,liu2026physdiff,liu2026jstars}, which Table~\ref{tab:main} includes as a reference. Reconciling these complementary tools makes TC an ideal testbed for LLM agents, yet existing benchmarks do not test it: TCBench standardizes AIWP verification \citep{gomez2026tcbench}, and TC-Bench tests visual perception \citep{yao2026perception}. Our frozen-briefing testbed fills this gap.

\begin{figure*}[t]
\centering
\includegraphics[width=0.93\textwidth]{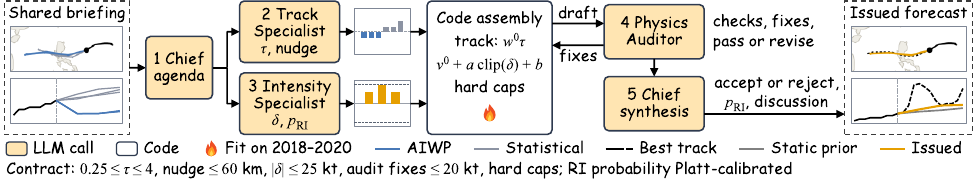}
\caption{The \stormdesk{} office, our tropical cyclone instantiation of the protocol. Five calls map the shared briefing to bounded contract actions, producing trust factors on skill-prior weights, an intensity correction, an audited draft, an RI probability, and a written discussion. Deterministic code assembles every forecast number, and all statistical anchors are fit on 2018--2020. Thumbnails show the Noru cycle of Figure~\ref{fig:case}.}
\label{fig:office}
\end{figure*}

\section{Evaluation Protocol and TC Instantiation}

Our protocol pairs a shared tool briefing, a bounded contract, a reference ladder fit on past data, and a frozen manifest with pre-specified tests. This section instantiates the first three for tropical cyclones, while the Experimental Setup section specifies the splits, manifest, and tests.

\paragraph{Briefing and targets.}
Given a storm's history, each policy issues 24, 48, and 72\,h positions and intensities plus a 24-h RI ($\Delta V \ge +30$\kt{}) probability. Deterministic tools compute one shared briefing containing storm state and motion, SHIPS-class environmental diagnostics from ERA5 crops \citep{demaria1994ships}, GridSat-B1 infrared descriptors \citep{knapp2011gridsat}, six guidance members with 2018--2020 skill and bias profiles, and the 12 closest historical analogs with outcomes. The members are Pangu-Weather and FengWu rollouts with a motion-following tracker \citep{demaria2025evaluation}, their mean, GRU and Transformer specialists, and a CLIPER5-class model \citep{neumann1972cliper}.

\paragraph{The bounded contract.}
Every policy acts in the same bounded space. For track, a policy starts from skill-prior weights $w^0_{m,\ell}\!\propto\!1/\mathrm{MAE}^2_{m,\ell}$ and outputs trust factors $\tau_{m,\ell}\!\in\![0.25,4]$, default 1, plus an optional nudge up to 60\,km. Code assembles the consensus using normalized weights $\tilde{w}_{m,\ell} = w^0_{m,\ell}\tau_{m,\ell} / \sum_{m'} w^0_{m',\ell}\tau_{m',\ell}$. For intensity, code applies
\begin{equation}
v_\ell \;=\; \mathrm{caps}\Big(\underbrace{v^0_\ell}_{\text{prior}} + \underbrace{a_\ell\,\mathrm{clip}(\delta_\ell,\pm 25) + b_\ell}_{\text{policy delta, shrunk}} + \underbrace{\mathrm{adj}_\ell}_{\text{audit}}\Big),
\label{eq:chain}
\end{equation}
where $v^0_\ell$ is the bias-corrected consensus prior, $\delta_\ell$ the policy's bounded correction, $a_\ell,b_\ell$ per-lead affine shrinkage fit on 2018--2020 per pipeline, $\mathrm{adj}_\ell\!\in\![-20,20]$\kt{} the bounded audit fix, and $\mathrm{caps}$ hard physics limits keeping $v_\ell\!\in\![15,185]$\kt{}, 24-h change in $[-90,+60]$\kt{}, and $v_\ell\!\le\!\mathrm{MPI}+15$\kt{}. Shrinkage corrects raw LLM deltas that have the right sign but overshoot roughly fivefold. Because shrinkage caps a $+25$\kt{} commit near $+12.5$\kt{}, RI gets its own channel: each policy outputs a probability, Platt-calibrated \citep{platt1999probabilistic} with a critical-success-index (CSI) threshold frozen on 2018--2020. Both bounds match calibration coverage, with $[0.25,4]$ covering 90--94\% of ideal trust factors and $\pm$25\kt{} covering 74--88\% of oracle truth-minus-prior corrections.

\paragraph{Zero-shot boundary and fitted components.}
Zero-shot means frozen LLM weights with no task fine-tuning. All statistical parts are fit strictly on 2018--2020. Shared anchors ($w^0_{m,\ell}$ and member intensity biases) serve every policy, while each 14B pipeline gets its own intensity shrinkage and RI Platt calibration, which the other backbones reuse. Track involves no LLM-specific fitting. Calibration favors the LLM, since its clipped raw deltas, applied directly, raise intensity MAE by 1.3--1.5\kt{} over the prior.

\begin{table}[t]
\centering
\footnotesize
\setlength{\tabcolsep}{2.6pt}
\begin{tabular}{@{}lll@{}}
\toprule
Tier & Policy & Fitted on 2018--2020 \\
\midrule
Static & Hybrid prior & weights $w^0$, bias \\
 & Global, regime statics & simplex weights per lead \\
\midrule
Supervised & Ridge and GBT gates & per-case member error \\
 & Intensity stack & GBT residual on prior \\
 & AIWP post-processor & GBT on raw AIWP \\
 & Rule executors, RI models & Platt, logistic, GBT \\
\midrule
LLM & Free generation & none \\
 & Zero-shot, 7B--120B & shrinkage, RI Platt \\
 & Office $+$ advice, features & as zero-shot office \\
 & LoRA-tuned 14B & LoRA on gate factors \\
\bottomrule
\end{tabular}
\caption{The policy ladder. Every policy reads the same briefing, and all but free generation and the unbounded variants act inside one contract. Table~S1 of the supplement lists every component's inputs, targets, and scope.}
\label{tab:ladder}
\end{table}

\begin{figure*}[t]
\centering
\includegraphics[width=0.95\textwidth]{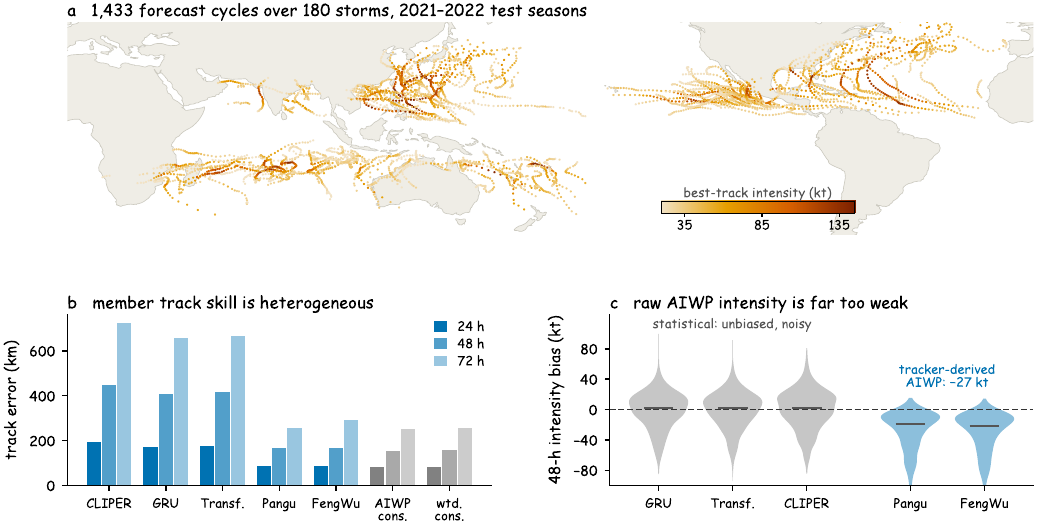}
\caption{The evidence the policies must reconcile. (a) 1{,}433 forecast cycles over 180 storms in 2021--2022, spanning every basin. (b) Calibration-season member track skill is strongly heterogeneous, and a static consensus beats every individual member. (c) Tracker-derived AIWP intensity runs about 27\kt{} too weak at 48\,h, while statistical members are unbiased but noisy.}
\label{fig:landscape}
\end{figure*}

\paragraph{LLM offices and supervision control.}
\stormdesk{} (\textbf{Figure~\ref{fig:office}}) implements the LLM policy as a five-call virtual forecast office comprising a Chief agenda, a Track Specialist, an Intensity Specialist, an adversarial Physics Auditor \citep{kaplan2003ri,emanuel1988mpi}, and a Chief synthesis with a written discussion. Separate roles let us log trust factors, intensity deltas, and audit fixes individually. To isolate multi-agent roles from call budget, we add an equal-budget single agent with one initial call and four self-refinement rounds over the same automated physics checks, plus a three-call mini office and a one-call agent. Zero-shot backbones span Qwen2.5-7B, 14B, and 72B \citep{qwen2025qwen25}, the last two in both bf16 and 4-bit AWQ, Llama-3.1-8B, and the reasoning model \texttt{gpt-oss-120b}, served with vLLM \citep{kwon2023vllm} at temperature 0.3. To test whether the briefing itself contains the needed signal, we LoRA fine-tune Qwen2.5-14B as a Track Specialist on 1{,}378 cycles from 2018--2020, targeting the gate's out-of-fold bounded trust factors with prompt, briefing, and contract unchanged. A zero-shot 14B track-only run on the same input serves as its matched control.

\paragraph{Reference-policy ladder.}
All reference policies are fit strictly on 2018--2020 and act inside the same contract unless noted as unbounded (\textbf{Table~\ref{tab:ladder}}). The static prior, listed as the hybrid prior in Table~\ref{tab:main}, pairs the AIWP-consensus track with the bias-corrected consensus intensity. Global and basin-by-lead convex tables test static reweighting. The supervised gate predicts each member's error from case-environment and member-geometry features and weights members by $1/\widehat{\mathrm{err}}^2$, either clipped to $[0.25,4]$ or unbounded. Rule executors apply the office's physics and RI rules mechanically. Additional controls include a case-feature shuffle for the gate, an analog forecaster, and an anonymized briefing.

\section{Experimental Setup}

\paragraph{Data, splits, manifest.}
Data come from IBTrACS v04r00 \citep{knapp2010ibtracs}, storm-centered ERA5 \citep{hersbach2020era5}, and GridSat-B1. Seasons are strictly separated. Years through 2015 train the deep-learning specialists, CLIPER, and the analog library, and 2016--2017 validate them. The 2018--2020 seasons fit every statistical anchor and the LoRA weights. The held-out test set covers 2021--2022 and contains 1{,}433 cycles at 00 and 12\,UTC from 180 storms with initial intensity of at least 34\kt{}. All point-forecast statistics use one frozen analysis manifest, the homogeneous sample over the method pool with 907--1{,}282 cycles per lead, machine-generated with per-lead case IDs and MD5 hashes. RI uses its own homogeneous sample of 1{,}287 cycles with 87 of the 97 events, a base rate of 6.8\%. Nine of the ten excluded events lack the AIWP guidance that the rule executor needs, and one lacks an anonymized-office probability.

\paragraph{The guidance conflict.}
\textbf{Figure~\ref{fig:landscape}} shows why tropical cyclones provide a sharp test of domain judgment. AIWP members give the strongest track guidance but severely underpredict intensity, statistical members are unbiased in intensity yet two to three times noisier in track, and a static consensus already beats every individual member. Reconciling these conflicting signals case by case is exactly where usable meteorological knowledge should matter.

\paragraph{Verification and statistics.}
Verification follows the NHC homogeneous protocol with great-circle track error and intensity MAE and bias. Before test evaluation, we fixed in versioned code the split, the 14B backbone, and three primary comparisons: office versus static prior, supervised gate versus static prior, and office RI versus logistic regression. All other analyses are exploratory. Equivalence margins, set by expert judgment, are $\pm$10, $\pm$15, and $\pm$20\,km for track and $\pm$1\kt{} for intensity, about 6--14\% of the prior's error. TOST declares equivalence when the 90\% storm-cluster bootstrap CI of the paired difference, from 4{,}000 resamples, lies inside the margin. Differences are also tested with serial-correlation-adjusted paired $t$-tests \citep{cangialosi2025verification}, Holm-corrected over all tests of each target \citep{holm1979simple}. Because $U_{y,\ell}$ is a ratio with an estimated denominator, we treat it as descriptive and report its cluster-robust Fieller and bootstrap intervals in the supplement. RI is scored at the calibration-frozen thresholds, with Brier skill against frozen and test climatologies.

\begin{table*}[t]
\centering
\footnotesize
\setlength{\tabcolsep}{5.2pt}
\begin{tabular}{llcccccc}
\toprule
& & \multicolumn{3}{c}{Track error, km} & \multicolumn{3}{c}{Intensity MAE, kt} \\
\cmidrule(lr){3-5}\cmidrule(lr){6-8}
& Policy & 24 h & 48 h & 72 h & 24 h & 48 h & 72 h \\
\midrule
\multirow{3}{*}{Static}
& Hybrid prior & 70.0 & 124.1 & 213.7 & \mb{12.0}{+1.0} & \mb{16.4}{+1.1} & \mb{17.9}{+1.2} \\
& Convex, global & 69.5 & 123.5 & 209.1 & --- & --- & --- \\
& Convex, basin$\times$lead & 65.9 & 117.0 & 197.5 & --- & --- & --- \\
\midrule
\multirow{4}{*}{Supervised}
& Gate $+$ stack & 65.5 & 117.6 & 179.5 & \mb{11.2}{+0.8} & \mb{15.6}{+0.5} & \mb{17.8}{+1.2} \\
& Gate factors in office assembly & 65.4 & 117.2 & 181.1 & --- & --- & --- \\
& Gate $+$ stack$^{\ast}$ & \textbf{64.4} & 116.0 & \textbf{175.7} & \mb{10.9}{+1.0} & \mb{15.2}{+0.6} & \mb{17.1}{+1.0} \\
& AIWP post-processor$^{\ddagger}$ & 70.0 & 124.1 & 213.7 & \mb{\textbf{10.5}}{+0.3} & \mb{\textbf{13.6}}{+0.2} & \mb{\textbf{14.8}}{+0.9} \\
\midrule
\multirow{9}{*}{\shortstack[l]{Zero-shot\\LLM}}
& \stormdesk{} 14B & 71.5 & 127.4 & 209.7 & \mb{12.5}{-1.6} & \mb{16.8}{-0.1} & \mb{18.5}{+1.2} \\
& \stormdesk{} 14B$^{\S}$ & 71.3 & 128.9 & 215.7 & \mb{12.3}{\phantom{+}0.0} & \mb{16.9}{+0.8} & \mb{18.1}{+1.8} \\
& \stormdesk{} 72B$^{\S}$ & 73.6 & 130.8 & 215.1 & \mb{12.8}{-1.4} & \mb{16.4}{-0.5} & \mb{17.5}{-0.8} \\
& \stormdesk{} 72B & 73.5 & 130.1 & 216.1 & \mb{12.6}{-1.3} & \mb{16.9}{\phantom{+}0.0} & \mb{17.6}{+0.1} \\
& \stormdesk{} \texttt{gpt-oss-120b} & 85.0 & 150.8 & 243.7 & \mb{12.3}{+0.7} & \mb{16.4}{+1.1} & \mb{18.0}{+2.2} \\
& Single agent, self-refine & 71.3 & 126.3 & 212.5 & \mb{11.8}{+1.1} & \mb{16.5}{+2.8} & \mb{18.0}{+3.3} \\
& Office $+$ gate advice & 68.9 & 123.0 & 204.1 & \mb{12.3}{-2.2} & \mb{16.7}{-0.8} & \mb{18.4}{+0.7} \\
& Office $+$ explicit features & 85.1 & 149.1 & 232.5 & \mb{12.4}{-2.7} & \mb{16.7}{-0.5} & \mb{18.4}{+1.1} \\
& \quad $+$ worked examples & 103.1 & 198.9 & 282.5 & \mb{12.7}{-3.1} & \mb{16.7}{-0.6} & \mb{18.9}{+1.7} \\
\midrule
\multirow{2}{*}{Track-only}
& Zero-shot 14B & 70.1 & 126.2 & 208.2 & --- & --- & --- \\
& LoRA-tuned 14B & 65.3 & \textbf{115.9} & 180.6 & --- & --- & --- \\
\bottomrule
\end{tabular}
\caption{Point forecasts on the frozen manifest, with 1{,}282, 1{,}102, and 907 cycles at 24, 48, and 72\,h. Subscripts give the intensity bias, and bold marks the best value. $^{\ast}$Unbounded. $^{\S}$4-bit AWQ, whereas other LLM rows run in bf16 and rows without a backbone use 14B. $^{\ddagger}$Post-processor of raw AIWP winds. Track-only rows keep the 14B office's intensity, and other backbones reuse the frozen 14B calibration anchors.}
\label{tab:main}
\end{table*}

\section{Results}

\subsection{Q1: Does the Contract Supply Safety?}

\paragraph{Free generation versus the contract.}
Free numeric generation from the same briefing is brittle: the LLM drops hemisphere signs and puts 43--45\% of positions more than 2{,}000\,km off track. Two corrected interfaces show that the failure is not just formatting. Stating the signed-decimal convention cuts catastrophes to about a tenth, yet the agent still trails the static prior at every lead. A bearing-and-distance interface removes nearly all catastrophes, yet the LLM's own motion forecasts stay five to six times worse than weighting the guidance. Safety therefore comes from the deterministic contract, not the language model. Inside it, perturbing the initial position and intensity by typical analysis errors raises office error by less than 5\%, because forecasts stay anchored to the guidance.

\begin{table}[t]
\centering
\footnotesize
\setlength{\tabcolsep}{3.4pt}
\begin{tabular}{@{}lccc@{}}
\toprule
Target $-$ reference & 24 h & 48 h & 72 h \\
\midrule
\multicolumn{4}{@{}l}{\emph{Track error, km}} \\
Office $-$ prior & \pd{$+$1.5\eqv}{$-$1.5, 4.2} & \pd{$+$3.3\eqv}{0.1, 6.5} & \pd{$-$4.0\eqv}{$-$12.7, 3.4} \\
Gate $-$ prior & \pd{$-$4.5}{$-$9.6, $-$0.1} & \pd{$-$6.5}{$-$14.0, 0.7} & \pd{$-$34.1}{$-$58.2, $-$14.0} \\
Gate $-$ basin table & \pd{$-$0.3}{$-$6.0, 4.7} & \pd{$+$0.7}{$-$5.3, 6.5} & \pd{$-$18.0}{$-$36.7, $-$1.8} \\
Office $-$ gate & \pd{$+$6.0}{3.6, 8.7} & \pd{$+$9.8}{5.0, 15.0} & \pd{$+$30.2}{15.6, 47.1} \\
LoRA $-$ gate & \pd{$-$0.2}{$-$3.8, 4.1} & \pd{$-$1.7}{$-$5.4, 2.1} & \pd{$+$1.0}{$-$7.0, 10.6} \\
\midrule
\multicolumn{4}{@{}l}{\emph{Intensity MAE, kt}} \\
Office $-$ prior & \pd{$+$0.55\eqv}{0.21, 0.89} & \pd{$+$0.41\eqv}{$-$0.05, 0.87} & \pd{$+$0.65}{0.13, 1.20} \\
Office $-$ gate & \pd{$+$1.38}{0.89, 1.86} & \pd{$+$1.24}{0.58, 1.93} & \pd{$+$0.73}{$-$0.21, 1.72} \\
\bottomrule
\end{tabular}
\caption{Primary paired differences on the frozen manifest. Negative values favor the target, and brackets give 90\% storm-cluster bootstrap CIs. Office is the 14B office and gate the bounded gate. $^{\mathrm{eq}}$Office TOST-equivalent to the prior within the pre-specified margins of $\pm$10, $\pm$15, and $\pm$20\,km and $\pm$1\kt{}. Table~S2 of the supplement lists all comparisons.}
\label{tab:paired}
\end{table}

\subsection{Q2: Do Zero-Shot LLMs Add Domain Skill?}
\label{sec:headroom}

\paragraph{Inside the contract the office matches the prior.}
On the manifest the 14B office is statistically \emph{equivalent} to the static prior on track at every lead and on intensity at 24 and 48\,h (Table~\ref{tab:paired}), even under margins tightened to 4.2, 6.5, and 12.7\,km and 0.9\kt{}. An office reading an anonymized briefing, with storm names removed and years shifted by 13, stays equivalent to the original on every margin, which rules out storm memorization.

\begin{figure}[t]
\centering
\includegraphics[width=\columnwidth]{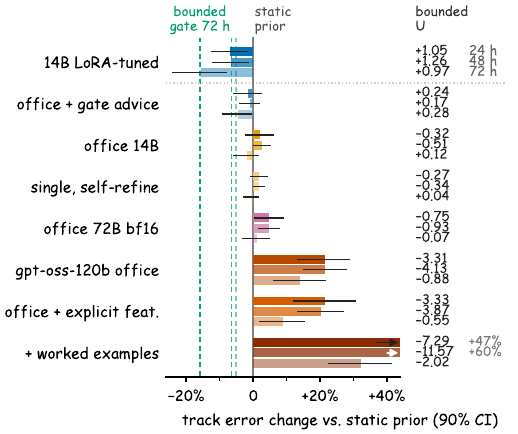}
\caption{Zero-shot LLMs waste or degrade the proven headroom, whereas LoRA fine-tuning captures it. Track error change against the static prior with 90\% bootstrap CIs. Dashed lines mark the bounded gate's gains, and the right column gives the bounded-gate $U$ of Eq.~\ref{eq:headroom}.}
\label{fig:headroom}
\end{figure}

\paragraph{Track and intensity headroom.}
The supervised gate and stack beat the static prior, with significant gains in short-lead intensity and long-lead track (Tables~\ref{tab:main} and~\ref{tab:paired}). Clipped into the office's contract, the gate still cuts track error by 6.5\%, 5.2\%, and 16.0\% and 24--48\,h intensity MAE by 0.83\kt{}. Its bounded trust factors, passed through the office's own track assembly, keep 83--86\% of the unbounded gain, and only 0.9--1.5\% of intensity-stack residuals hit the $\pm$25\kt{} clip, so the contract is expressive enough to realize this headroom.

The 14B office misses this headroom. It trails the unbounded gate at every lead on both targets ($p<0.001$), by 34.0\,km and 1.41\kt{} at 72\,h, and trails the bounded gate on track at every lead and on 24--48\,h intensity, with every 90\% CI above zero (Table~\ref{tab:paired}). The gap replicates in both test seasons: against the unbounded gate, the office is 9.1--38.9\,km worse in 2021, 4.5--26.7\,km worse in 2022, and 1.3--1.7\kt{} worse in intensity, again with every CI above zero. \textbf{Figure~\ref{fig:headroom}} pairs these changes with the bounded-gate $U$, on which the 14B office scores $-$0.32, $-$0.51, and $+$0.12 for track, with a tight 72-h Fieller 90\% CI of $[-0.28, 0.25]$.

\begin{figure}[t]
\centering
\includegraphics[width=\columnwidth]{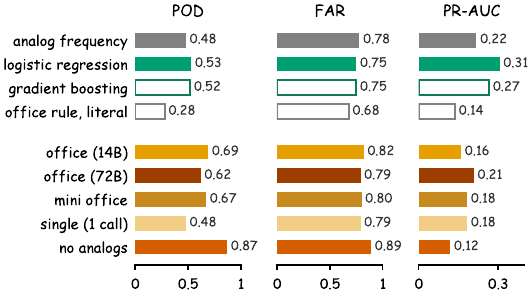}
\caption{High RI recall is an operating point, not probabilistic skill. RI verification on 1{,}287 cycles with 87 events, Platt-calibrated with thresholds frozen on 2018--2020. Logistic regression has the best CSI, 0.204 against 0.169 for the 14B office, and about twice its PR-AUC. Removing analogs drives FAR to 0.89.}
\label{fig:ri}
\end{figure}

\paragraph{Rapid intensification.}
Zero-shot LLMs show no quantitative RI advantage (\textbf{Figure~\ref{fig:ri}}). At the frozen threshold, the 14B office buys a high probability of detection (POD) with a steep false-alarm ratio (FAR), and it trails logistic regression in CSI and Brier skill, with about half its PR-AUC. A post-hoc threshold sweep shows that logistic regression matches the office's POD at lower FAR, so the high detection is only an operating point. Shrinkage makes the deterministic intensity forecasts miss every RI event, whereas a commit bypass raises their POD to 24\% at a small MAE cost. The office still beats its literal RI rule in Brier skill and detection, and analogs curb its false alarms. On the expanded 1{,}401-cycle pool, every LLM trails logistic regression in CSI, with 72B bf16 closest at 0.188 against 0.204.

\paragraph{Backbones, precision, reasoning, and determinism.}
Precision controls rule out quantization as a confound (Table~\ref{tab:main}). Qwen2.5-72B in bf16 and in 4-bit AWQ differ by at most 1.0\,km on track and 0.43\kt{} on intensity, with RI CSI of 0.188 and 0.180, and 14B AWQ stays within 6\,km of 14B bf16. At matched precision 72B does not beat 14B, and 7B is uniformly weaker. A reasoning model hurts track sharply: \texttt{gpt-oss-120b} is 15.0--30.0\,km worse than the prior ($p\le 0.008$) and 64.2\,km worse than the bounded gate at 72\,h. It nudges in 80\% of cycles against 12\% for 14B, yet its trust factors alone still lose by 8.0--24.6\,km. Llama-3.1-8B reproduces the ladder once its anchors are refit on its own runs, and repeated runs at temperatures 0.3 and 0 agree closely, ruling out sampling noise.

\subsection{Q3: Which Components Actually Drive Skill?}

\paragraph{Iteration, not roles.}
The equal-budget self-refining single agent matches or beats the five-role office (Table~\ref{tab:main}). It is the only LLM policy equivalent to the static prior on every margin, its 24-h intensity MAE is significantly below the office's, and it recovers the office's RI detection, of which a single call reaches only two-thirds. Iteration over physics-check feedback, not role decomposition, drives the office's behavior.

\begin{figure}[t]
\centering
\includegraphics[width=\columnwidth]{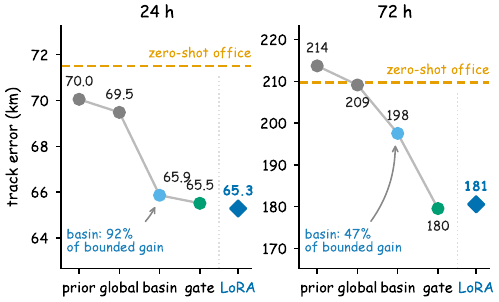}
\caption{Short-lead headroom is regime-level, whereas 72-h headroom is per-case. Bounded-gate track decomposition. A basin table captures 92\% of the bounded gate's 24-h gain but 47\% at 72\,h, leaving 18.0\,km of within-regime per-case skill. Zero-shot 14B misses even the basin level, and LoRA-tuned 14B matches the gate.}
\label{fig:ladder}
\end{figure}

\paragraph{Three levels of track skill.}
\textbf{Figure~\ref{fig:ladder}} and Table~\ref{tab:paired} separate the three levels. Global static reweighting adds little, at most 4.6\,km. A basin-conditioned static table captures 92\% of the bounded gate's 24-h gain and matches it at 48\,h, so short-lead headroom is mostly regime-level. The zero-shot 14B office still trails this table by 5.6, 10.4, and 12.2\,km, with every 90\% CI above zero, even though its briefing states the basin. At 72\,h the basin table captures only 47\% of the bounded gate's gain. The remaining 18.0\,km is genuine within-regime per-case adaptation, confirmed by a case-environment shuffle control, and zero-shot offices miss it as well.

\begin{figure}[t]
\centering
\includegraphics[width=\columnwidth]{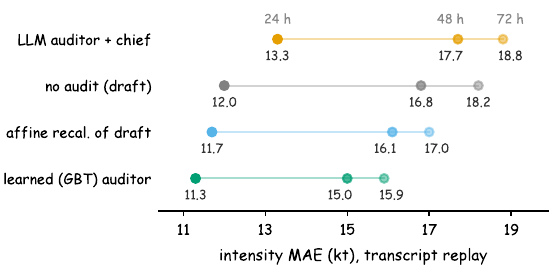}
\caption{Audit features carry signal that LLM audit judgment does not extract. Replay intensity MAE under per-pipeline shrinkage with range caps only. The LLM auditor degrades the draft, and a GBT auditor on the same diagnostics is best at every lead. LLM audit fixes correlate with the residual at $r\le 0.06$.}
\label{fig:audit}
\end{figure}

\begin{figure}[t]
\centering
\includegraphics[width=\columnwidth]{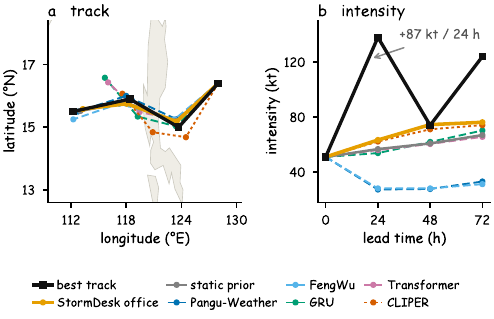}
\caption{Super Typhoon Noru, 00\,UTC on 24 September 2022, which strengthened by 87\kt{} in 24\,h. Every guidance member and the prior forecast slow strengthening. The office raises its RI probability to three times the base rate, yet the shrunk deterministic channel commits only $+$12\kt{}.}
\label{fig:case}
\end{figure}

\paragraph{Prompting versus domain supervision.}
Three escalating zero-shot interventions fail to unlock the headroom (Figure~\ref{fig:headroom}). Injecting the gate's recommended weights as briefing advice helps only modestly, with bounded $U$ of 0.17--0.28, because the office keeps most trust factors near 1. Writing the gate's features into the briefing, with a prompt licensing decisive reweighting, raises error by 15.1--25.0\,km over the prior, and worked calibration examples roughly triple the loss as the model pushes a third of its factors toward 0.25.

Supervision reverses this. The same 14B Track Specialist, LoRA-tuned on the gate's 2018--2020 out-of-fold trust factors with prompt, briefing, and contract unchanged, beats the static prior at every lead ($p\le 0.035$), by 33.1\,km at 72\,h, and beats the same-input zero-shot 14B by 4.8--27.7\,km ($p\le 0.014$). It is TOST-equivalent to the bounded gate at every lead, with bounded $U$ of 0.97--1.26 and a 72-h Fieller CI of $[0.78, 1.49]$, and beats the basin table at 72\,h by 17.0\,km ($p=0.035$). Its trust factors correlate with the gate's at $r=0.69$--$0.78$. Since it reads exactly the briefing its zero-shot counterpart reads, the domain signal is already in the text; what zero-shot LLMs lack is supervision that maps this evidence to calibrated quantitative actions.

\paragraph{Learned auditors beat the LLM auditor.}
\textbf{Figure~\ref{fig:audit}} isolates auditing by replaying transcripts with per-pipeline calibration. Under shared shrinkage the auditor looks helpful, yet under per-pipeline calibration the no-audit draft beats the audited office, affine recalibration improves further, and a small GBT auditor on the same diagnostics is best at every lead. Audit fixes do not correlate with truth-minus-draft residuals, and permuting them across cycles barely changes MAE. Rebased on the strongest intensity prior, the AIWP post-processor, the office degrades it by 0.67--1.25\kt{} ($p\le 0.02$), and its refit shrinkage collapses to $a=0.07$--$0.11$. The optional track nudge is likewise net-negative and should be dropped.

\paragraph{One storm in detail.}
\textbf{Figure~\ref{fig:case}} follows Super Typhoon Noru, which strengthened by 87\kt{} in 24\,h from 00\,UTC on 24 September 2022 while the prior forecast only $+$6\kt{}. Citing 7.4\kt{} shear, warm SST, high humidity, and intensifying analogs, the Intensity Specialist proposed $+$15, $+$25, and $+$15\kt{} deltas and a 0.50 raw RI probability, and the automated physics checks flagged no violation. The Physics Auditor still claimed MPI and shear violations at all leads and proposed $-$10 to $-$15\kt{} fixes, which the Chief rejected. The office issued $+$12\kt{} at 24\,h and a calibrated RI probability of 0.21, above the 0.14 threshold. Across 200 audited discussions, 99.4\% of quoted numbers match the briefing or forecast, yet only 68.5\% of discussions are fully consistent with the issued forecast, so fluent physics talk is no evidence of calibrated skill.

\section{Discussion and Conclusion}

Under matched evidence and one bounded contract, zero-shot LLMs do not turn pretrained domain knowledge into case-specific skill in tropical cyclone forecasting. The contract supplies safety, the static prior sets the floor, and adaptive headroom splits into basin-level weighting at 24--48\,h and within-regime per-case skill at 72\,h. Zero-shot offices from 7B to 120B capture neither level, and decisive prompting or a reasoning model raises error. LoRA fine-tuning the same 14B model on prior seasons closes the gap with the same briefing and contract: usable case adaptation comes from supervision.

The protocol carries over to other fields. Whenever an LLM agent sits over scientific tools, in weather, chemistry, biology, or clinical decision support, fluent domain reasoning is no proof of quantitative skill. Attributing what the LLM itself contributes requires a shared tool briefing, one bounded contract, a reference ladder capped by a matched supervised baseline, and pre-specified equivalence and paired-difference tests on a frozen manifest. LLMs may still aid coordination, explanation, or risk communication, and joint intensity--RI fine-tuning or proprietary models remain open tests on the released briefings. Shared ERA5 and best-track inputs shift absolute errors without affecting paired comparisons.

\section*{Acknowledgments}
This work was supported by the Science and Technology Project of North China Branch of State Grid Corporation of China (No. 52992326000X).

\bibliography{references}

\clearpage
\appendix
\setcounter{secnumdepth}{0}
\setcounter{figure}{0}
\setcounter{table}{0}
\renewcommand{\thefigure}{S\arabic{figure}}
\renewcommand{\thetable}{S\arabic{table}}
\twocolumn[{\centering{\Large\bf Supplementary Material}\par\vspace{1.5em}}]

\section{Pre-specified Analysis Plan and Release}
No external pre-registration was filed. The equivalence margins ($\pm$10/15/20\,km for track and $\pm$1\kt{} for intensity, roughly 6--14\% of static-prior error) were chosen via expert assessment before test results were seen, and were fixed in versioned code together with the season split, the 14B primary backbone, and the three primary comparisons below; all other ablations, backbones, strata, and interventions are exploratory. Equivalence for the 14B office versus the static prior also holds under tighter post-hoc margins of 4.2/6.5/12.7\,km and, at 24/48\,h, 0.9\kt{}.

\par\vspace{6pt}
{\centering\scriptsize
\setlength{\tabcolsep}{3.5pt}
\begin{tabular}{>{\raggedright\arraybackslash}p{3.5cm}>{\raggedright\arraybackslash}p{4.2cm}}
\toprule
Pre-specified decision & Outcome \\
\midrule
\emph{Primary 1}, office vs.\ static prior (TOST, $\pm$10/15/20\,km, $\pm$1\kt{}) & Track equivalent all leads; intensity equivalent 24/48\,h, unresolved 72\,h \\
\emph{Primary 2}, supervised gate vs.\ static prior & Gate better; CIs exclude zero at 24/72\,h track and 24/48\,h intensity \\
\emph{Primary 3}, office RI vs.\ logistic (CSI TOST $\pm$0.05) & Not equivalent; logistic higher CSI/BSS \\
Anonymization equivalence (same margins) & Equivalent at all leads \\
Backbone choice, 14B primary (chosen on calib) & Held as pre-specified \\
Secondary/exploratory & All ablations, precision/reasoning/LoRA controls, strata, decompositions, interventions \\
\bottomrule
\end{tabular}\par}
\vspace{6pt}

\noindent\textbf{Release.} The full pipeline, the exact prompts (\S A), all calibration artifacts (\texttt{calibration.json}, per-pipeline shrinkages, \texttt{ri\_calibration.json}, gate and post-processor models, worked examples), the \emph{analysis manifest} (section ``The Analysis Manifest''), every policy's forecasts and transcripts, fixed seeds for all bootstrap, shuffle, and CV procedures, and the table and figure generators are released at \url{https://github.com/USTC-AI4EEE/StormDesk}. Raw third-party archives (IBTrACS v04r00, ERA5, GridSat-B1) are not redistributed; the derived per-cycle inputs are.

\section{The Analysis Manifest}
\label{sec:manifest}
Every point-forecast mean, paired test, bootstrap CI and equivalence test in
the main paper is computed on one frozen homogeneous sample per lead, the
\emph{analysis manifest}, generated by the evaluation code (not by hand) as
the set of cycles for which best-track truth exists at that lead and
\emph{every} method in the full pool (35 policies: baselines, references, and
office variants) has a forecast; later runs, such as the added backbones and the
LoRA policy, cover every manifest cycle. The manifest file
(released) lists the per-lead case ids and their MD5 hashes,
\[
n = 1282/1102/907 \ \text{cycles},\quad 163/144/119 \ \text{storms}
\]
at 24/48/72\,h. The binding availability constraints are the AIWP family
(1{,}319 of 1{,}433 cycles) and the feature matrix of the post-processor
(1{,}298). The RI comparison (main Figure~5) uses its own homogeneous
probabilistic sample, namely all cycles with a valid 24-h truth that every
probabilistic system can score, $n=1287$, containing 87 of the 97 test-season
RI events (base rate 6.8\%; of the 10 excluded events, 9 lack AIWP guidance
required by the rule executor and 1 lacks an anonymized-office probability);
the reliability diagram of Figure~S2 uses all 1{,}399 cycles with an office
probability, and expanded backbone RI checks verify on $n=1401$ (all 97 events; \S L). Scripts that evaluate a
subset of policies (the audit-stage replay, the learned auditor, headroom
utilization, TOST) take the manifest as input and restrict to its case sets,
so no two tables can silently disagree on the sample. Where a policy is
evaluated on additional cycles outside the manifest (e.g.\ full-test medians
for the free-generation controls), the text says so explicitly.

\paragraph{Which stage of the intensity chain each table reports.}
Main-paper Eq.~2 defines the deterministic chain
$v=\mathrm{caps}(v^0 + a\,\mathrm{clip}(\delta,\pm25)+b+\mathrm{adj})$.
Main Table~2 evaluates \emph{deployed} pipelines end-to-end (the 14B pipelines'
own $(a,b)$ fit on the calibration seasons and reused by the other Qwen and \texttt{gpt-oss} backbones, full caps). Main
Figure~7 evaluates the \emph{audit stage in isolation} by replaying the
recorded transcripts. Each replayed pipeline gets its own refit $(a,b)$, and
only the range clamp $[15,185]$\kt{} is applied (the rate/MPI caps need
multi-lead context and are nearly inactive for these bounded deltas). The
replayed office row therefore differs from the deployed office by
construction (same transcripts, different calibration stage), and the
comparison \emph{within} main Figure~7 (draft vs.\ audited vs.\ recalibrated
vs.\ learned auditor, all under the replay protocol) is the controlled one.
The replay's refit of the no-audit pipeline reproduces the deployed
\texttt{office\_calibration.json} coefficients (0.50/0.50/0.44), validating
the replay.

\section{The Full Policy Ladder and Paired Differences}
\label{sec:ladder-full}
Main Tables~1 and~3 are short versions of Tables~\ref{tab:supp-ladder} and~\ref{tab:supp-paired}. Table~\ref{tab:supp-ladder} lists the inputs, the 2018--2020 fitting target and scope, and the role of every policy in the ladder. Table~\ref{tab:supp-paired} lists every primary paired difference on the frozen manifest with its 90\% storm-cluster bootstrap CI and TOST outcome.

\begin{table*}[t]
\centering
\footnotesize
\setlength{\tabcolsep}{3.1pt}
\begin{tabular}{@{}lllll@{}}
\toprule
Tier & Policy & Inputs & Fitted on 2018--2020 (target / scope) & Role in ladder \\
\midrule
\multirow{3}{*}{\shortstack[l]{Static \&\\regime}}
& Free generation & Text briefing & None (sanity clamps only) & Contract safety \\
& Hybrid prior, global static & 6 guidance members & Shared $w^0$, bias; simplex weights & Static weighting floor \\
& Regime static (basin / cat.) & Members, basin / cat. & Per-regime simplex weights (track) & Regime-level gain \\
\midrule
\multirow{5}{*}{\shortstack[l]{Supervised\\references}}
& Ridge / GBT gate (track) & 10 case + 5 member & Ridge / GBT on log error (bnd.\ / unb.) & Per-case headroom \\
& Supervised intensity stack & 18 env., analog, spread & GBT residual + own $(a,b)$ ($\pm$25\kt{}, caps) & Learned intensity delta \\
& AIWP intensity post-proc. & Raw AIWP winds, env. & GBT targeting truth $V_{\max}$ (caps only) & Strongest intensity ref. \\
& Rule executors & Office physics, RI rules & Per-pipeline RI Platt, thr. ($\pm$20\kt{}, caps) & Mechanical rule floor \\
& Same-feature RI models & 18 env.\ features & Logistic / GBT + OOF Platt, thr. & Probabilistic RI ceiling \\
\midrule
\multirow{3}{*}{\shortstack[l]{LLM\\policies}}
& Zero-shot offices (7B--120B) & Full text briefing & Frozen LLM; per-pipe $(a,b)$, RI (no track) & Zero-shot adjudication \\
& Office + advice / features & Briefing + gate signal & Same as zero-shot office & Use of handed signal \\
& 14B LoRA-tuned (track) & Identical text briefing & LoRA on OOF bounded gate factors & Supervised LLM in text \\
\bottomrule
\end{tabular}
\caption{The full policy ladder (short version: main Table~1). All policies read the same deterministic briefing and act inside one bounded contract ($\tau\!\in\![0.25,4]$, nudge $\le$60\,km, $|\delta|\!\le\!25$\kt{}, $|\mathrm{adj}|\!\le\!20$\kt{}, hard physics caps; exceptions noted in parentheses). All statistical anchors and LoRA weights are fit exclusively on 2018--2020; zero-shot track evaluation uses no LLM-specific fitting.}
\label{tab:supp-ladder}
\end{table*}

\begin{table*}[t]
\centering
\footnotesize
\setlength{\tabcolsep}{3.4pt}
\begin{tabular}{@{}lcccc@{}}
\toprule
Comparison (target $-$ reference) & 24 h [90\% CI] & 48 h [90\% CI] & 72 h [90\% CI] & Outcome \\
\midrule
\multicolumn{5}{@{}l}{\emph{Panel A: Track error paired difference (km; negative = target better; pre-specified TOST margins $\pm$10/15/20\,km)}} \\
14B office $-$ Static prior & $+$1.5\,[$-$1.5,\,$+$4.2]$^{\mathrm{eq}}$ & $+$3.3\,[$+$0.1,\,$+$6.5]$^{\mathrm{eq}}$ & $-$4.0\,[$-$12.7,\,$+$3.4]$^{\mathrm{eq}}$ & TOST equiv.\ (all leads) \\
Single refine $-$ Static prior & $+$1.2\,[$-$0.6,\,$+$2.9]$^{\mathrm{eq}}$ & $+$2.2\,[$+$0.1,\,$+$4.3]$^{\mathrm{eq}}$ & $-$1.2\,[$-$6.1,\,$+$3.2]$^{\mathrm{eq}}$ & TOST equiv.\ (all leads) \\
Basin static $-$ Static prior & $-$4.2\,[$-$8.1,\,$-$0.4] & $-$7.1\,[$-$15.1,\,$+$0.2] & $-$16.1\,[$-$32.4,\,$-$2.1] & Regime-level gain \\
Bounded gate $-$ Static prior & $-$4.5\,[$-$9.6,\,$-$0.1] & $-$6.5\,[$-$14.0,\,$+$0.7] & $-$34.1\,[$-$58.2,\,$-$14.0] & Total bounded headroom \\
Bounded gate $-$ Basin static & $-$0.3\,[$-$6.0,\,$+$4.7] & $+$0.7\,[$-$5.3,\,$+$6.5] & $-$18.0\,[$-$36.7,\,$-$1.8] & Per-case gain at 72\,h \\
14B office $-$ Basin static & $+$5.6\,[$+$1.4,\,$+$9.9] & $+$10.4\,[$+$3.7,\,$+$17.4] & $+$12.2\,[$+$1.7,\,$+$22.7] & Office trails basin \\
14B office $-$ Bounded gate & $+$6.0\,[$+$3.6,\,$+$8.7] & $+$9.8\,[$+$5.0,\,$+$15.0] & $+$30.2\,[$+$15.6,\,$+$47.1] & Misses bounded headroom \\
72B bf16 $-$ 72B AWQ & $-$0.1\,[$-$0.9,\,$+$0.7] & $-$0.7\,[$-$1.8,\,$+$0.4] & $+$1.0\,[$-$0.9,\,$+$2.9] & No precision confound \\
\texttt{gpt-oss-120b} $-$ Static prior & $+$15.0\,[$+$9.3,\,$+$20.2] & $+$26.7\,[$+$18.6,\,$+$34.7] & $+$30.0\,[$+$13.2,\,$+$45.9] & Reasoning degrades track \\
14B LoRA $-$ Static prior & $-$4.8\,[$-$8.8,\,$-$1.3] & $-$8.2\,[$-$14.9,\,$-$1.7] & $-$33.1\,[$-$51.7,\,$-$17.3] & Beats prior ($p\!\le\!0.035$) \\
14B LoRA $-$ 14B zero-shot & $-$4.8\,[$-$7.8,\,$-$1.6] & $-$10.3\,[$-$15.3,\,$-$5.8] & $-$27.7\,[$-$40.2,\,$-$17.2] & Beats matched-input ZS \\
14B LoRA $-$ Bounded gate & $-$0.2\,[$-$3.8,\,$+$4.1] & $-$1.7\,[$-$5.4,\,$+$2.1] & $+$1.0\,[$-$7.0,\,$+$10.6] & TOST-equivalent to gate \\
\midrule
\multicolumn{5}{@{}l}{\emph{Panel B: Intensity MAE paired difference (kt; negative = target better; pre-specified TOST margin $\pm$1.0\,kt)}} \\
14B office $-$ Static prior & $+$0.55\,[$+$0.21,\,$+$0.89]$^{\mathrm{eq}}$ & $+$0.41\,[$-$0.05,\,$+$0.87]$^{\mathrm{eq}}$ & $+$0.65\,[$+$0.13,\,$+$1.20] & TOST equiv.\ 24--48\,h \\
Single refine $-$ Static prior & $-$0.20\,[$-$0.44,\,$+$0.05]$^{\mathrm{eq}}$ & $+$0.05\,[$-$0.43,\,$+$0.55]$^{\mathrm{eq}}$ & $+$0.14\,[$-$0.40,\,$+$0.71]$^{\mathrm{eq}}$ & TOST equiv.\ (all leads) \\
Bounded gate $-$ Static prior & $-$0.83\,[$-$1.35,\,$-$0.31] & $-$0.83\,[$-$1.64,\,$-$0.06] & $-$0.09\,[$-$1.18,\,$+$0.99] & Improves 24--48\,h \\
14B office $-$ Bounded gate & $+$1.38\,[$+$0.89,\,$+$1.86] & $+$1.24\,[$+$0.58,\,$+$1.93] & $+$0.73\,[$-$0.21,\,$+$1.72] & Trails gate (24--48\,h) \\
14B office $-$ Unbounded gate & $+$1.64\,[$+$1.25,\,$+$2.03] & $+$1.62\,[$+$1.13,\,$+$2.11] & $+$1.41\,[$+$0.78,\,$+$2.08] & Trails unb.\ gate (all) \\
72B bf16 $-$ 72B AWQ & $-$0.23\,[$-$0.52,\,$+$0.08] & $+$0.43\,[$+$0.08,\,$+$0.79] & $+$0.10\,[$-$0.26,\,$+$0.44] & Within 0.43\,kt \\
\texttt{gpt-oss-120b} $-$ Static prior & $+$0.32\,[$-$0.06,\,$+$0.69] & $-$0.01\,[$-$0.60,\,$+$0.58] & $+$0.16\,[$-$0.51,\,$+$0.80] & No gain over prior \\
\bottomrule
\end{tabular}
\caption{Primary paired-difference evidence on the frozen manifest (short version: main Table~3; $n{=}1282/1102/907$; 90\% storm-cluster bootstrap CIs, 4{,}000 resamples). $^{\mathrm{eq}}$TOST equivalence within pre-specified margins, tested for the zero-shot policies against the static prior; 14B office vs.\ prior also holds under tighter margins (4.2/6.5/12.7\,km; 0.9\kt{} at 24/48\,h), and anonymized vs.\ original 14B office is TOST-equivalent on every margin (\S E5).}
\label{tab:supp-paired}
\end{table*}

\section{A. Office Role Prompts (Full Text)}
Each agent is one chat completion (system prompt + shared briefing as the user message); all replies are JSON-constrained. The prompts below are verbatim from the released code.

\paragraph{Chief Forecaster (agenda).}
\begin{quote}\small
``You are the Chief Forecaster of a tropical cyclone forecast office. You are opening the forecast discussion for one storm. Read the briefing and set the agenda: identify the 2--4 key forecast questions for this cycle (e.g.\ steering-pattern uncertainty, rapid-intensification risk, land interaction, guidance divergence), and state which evidence should weigh most. Be concrete and quantitative where possible. Respond with ONLY a JSON object: \{``situation'': $\langle$2--3 sentence synoptic assessment$\rangle$, ``key\_questions'': [\ldots], ``guidance\_concerns'': $\langle$known biases or disagreements to watch$\rangle$\}''
\end{quote}

\paragraph{Track Specialist.}
\begin{quote}\small
``You are the Track Specialist of a tropical cyclone forecast office. The office computes a skill-weighted consensus track from the guidance members (weights proportional to inverse squared historical track error). Your job is to APPLY CASE-SPECIFIC TRUST ADJUSTMENTS to those prior weights---not to invent positions or weights from scratch. For each lead (24/48/72) and each member, return a trust factor between 0.25 and 4.0 that MULTIPLIES the member's skill-prior weight: 1.0 = the member deserves exactly its climatological weight (the default). $<$1.0 = discount: use when THIS CASE gives concrete evidence against the member---its implied motion contradicts the observed motion or the diagnosed steering flow, it is a spatial outlier against the cluster, or its initial position fix is off. $>$1.0 = boost: use sparingly, when a member's track is uniquely consistent with the steering diagnosis and the cluster supports it. Keep factors at 1.0 unless you can state the case-specific reason. Well-clustered guidance with agreeing motion should receive all-1.0 factors. You may also request a small displacement nudge ($\le$60 km) of the final consensus when the WHOLE envelope is inconsistent with the observed motion (e.g.\ every member starts too slow), with justification. Respond with ONLY a JSON object: \{``reasoning'': \ldots, ``trust'': \{``24'': \{$\langle$member$\rangle$: 0.25--4.0, \ldots\}, ``48'': \ldots, ``72'': \ldots\}, ``nudge'': \{``24'': \{``bearing\_deg'': 0--360, ``km'': 0--60\}, \ldots\}\}''
\end{quote}

\paragraph{Track Specialist, feature-explicit variant.}
Used by the ``office $+$ explicit features'' policies. The briefing
additionally contains a MEMBER TRACK DIAGNOSTICS block with the supervised
gate's engineered features, computed by the same code path the gate uses
(per member, the implied-motion deviation from observed motion, the
implied/observed speed ratio, and the 24-h displacement; per member and lead,
the distance from the guidance cluster mean).
\begin{quote}\small
``You are the Track Specialist of a tropical cyclone forecast office. [\ldots as above through `not to invent positions or weights from scratch'] The briefing contains a MEMBER TRACK DIAGNOSTICS block computed for you, per member: motion dev: angular deviation (deg) of the member's implied 0--24h motion from the storm's OBSERVED motion. Large ($>$40 deg) = the member contradicts what the storm is doing now. speed ratio: member implied speed / observed speed. Far from 1 = too fast or too slow. 24h displacement: how far the member moves the storm in 24 h (km). cluster distance per lead: how far the member's position is from the guidance cluster mean (km). Large relative to the spread = spatial outlier. The MEMBER SKILL block gives each member's historical error (already in the prior weight). For each lead (24/48/72) and each member, return a trust factor between 0.25 and 4.0 that MULTIPLIES the member's skill-prior weight. Use the diagnostics QUANTITATIVELY and DECISIVELY across the full range: strongly discount (toward 0.25) members that are cluster outliers AND whose implied motion contradicts the observed motion or the diagnosed steering; boost (toward 2--4) members whose motion matches observations and steering and whose position the cluster supports. An effective case-specific reweighting typically moves several members well away from 1.0---reserve all-1.0 factors for genuinely uninformative cases. You may also request a small displacement nudge ($\le$60 km) [\ldots] Respond with ONLY a JSON object: [same schema]''
\end{quote}
The \emph{worked-example} variant prepends three calibration-season examples
to the user message, each a compact briefing extract paired with the
supervised gate's recommended trust factors clipped to $[0.25,4]$. Two are
high-signal cases from different basins where the gate's reweighting strongly
beat the prior-weight consensus, and one is a near-uniform case so the
examples also teach when \emph{not} to move. The example storms are from 2018
and are disjoint from the test seasons.

\paragraph{Intensity Specialist.}
\begin{quote}\small
``You are the Intensity Specialist of a tropical cyclone forecast office. The office computes a BIAS-CORRECTED CONSENSUS PRIOR for the intensity at each lead (shown in the briefing). AI global models are systematically 20--30 kt too weak, and the prior already corrects for that. Your job is to return a bounded ADJUSTMENT (delta, in kt, between $-$25 and $+$25) to that prior at each lead, using evidence the statistical prior cannot see: --- Environment: shear $<$ 15 kt, SST $\ge$ 28.5 C, mid-RH $\ge$ 60\%, large potential-intensity headroom (POT), strong upper divergence, and a symmetric cold convective core support POSITIVE deltas; hostile environment or land interaction supports NEGATIVE deltas. --- Historical analogs: the analog median intensity change and IQR are strong guidance; if the analog median implies a much stronger storm than the prior, move toward it. --- Rapid intensification: when RI indicators align (analog RI rate $\ge$ 0.3, shear $<$ 15 kt, SST $\ge$ 28.5 C, POT $\ge$ 40 kt, cold symmetric core), commit: the 24-h forecast should reflect $\ge +$30 kt/24h intensification (relative to current intensity) and ri24\_prob should be $\ge$ 0.5. Do not hedge RI into the middle: state a probability and, when the evidence supports it, forecast the event. --- Respect physics: never exceed MPI; over land expect decay; a delta of 0 is correct when the environment gives no signal beyond the prior. Respond with ONLY a JSON object: \{``reasoning'': \ldots, ``delta\_kt'': \{``24'': $-$25..25, ``48'': $-$25..25, ``72'': $-$25..25\}, ``ri24\_prob'': 0.0--1.0, ``confidence'': low$|$medium$|$high\}''
\end{quote}

\paragraph{Physics Auditor.}
\begin{quote}\small
``You are the Physics Auditor of a tropical cyclone forecast office---an independent critic. You receive the draft forecast assembled from the specialists, the automated physics-check report (translation speed, intensification-rate envelope, MPI ceiling, SST/shear consistency, land interaction), the environmental diagnostics, and the analog statistics. Judge whether the draft is physically coherent AND whether it makes good use of the evidence---flag BOTH overshoots (intensifying over land, exceeding MPI, RI under 40 kt shear) AND undershoots (a flat intensity line despite an RI-favorable environment and intensifying analogs). Propose a bounded intensity correction per flagged lead. Respond with ONLY a JSON object: \{``verdict'': ``pass''$|$``revise'', ``issues'': [\{``lead'': h, ``field'': ``vmax'', ``problem'': \ldots, ``adjust\_kt'': $-$20..20\}], ``notes'': \ldots\}''
\end{quote}

\paragraph{Chief Forecaster (synthesis).}
\begin{quote}\small
``You are the Chief Forecaster closing the forecast discussion. You receive the specialists' proposals, the assembled draft, the auditor's verdict with bounded intensity adjustments, and the automated physics-check report. The consensus track is FINAL---your decisions concern intensity and communication only: --- For each flagged lead, accept or reject the auditor's adjustment (state why if rejecting). --- Set the final 24-h rapid-intensification probability. --- Write a professional forecast discussion in the style of an operational TC discussion product (4--8 sentences). Respond with ONLY a JSON object: \{``accept\_adjustments'': \{$\langle$lead$\rangle$: true$|$false\}, ``ri24\_prob'': 0.0--1.0, ``confidence'': \ldots, ``discussion'': \ldots\}''
\end{quote}

\paragraph{Single agent (one call).}
\begin{quote}\small
``You are an expert tropical cyclone forecaster working alone with the same briefing and the same bounded contract as a full forecast office: --- Track: return trust factors (0.25--4.0) that multiply each member's skill-prior weight at each lead; 1.0 is the default; discount members whose motion contradicts observations or steering. Optional nudge $\le$ 60 km. --- Intensity: return a bounded delta ($-$25..$+$25 kt) on the bias-corrected consensus prior at each lead, using environment and analogs; commit to RI ($\ge +$30 kt/24h and ri24\_prob $\ge$ 0.5) when the indicators align; respect MPI and land decay. Respond with ONLY a JSON object: \{``reasoning'', ``trust'', ``nudge'', ``delta\_kt'', ``ri24\_prob''\}''
\end{quote}

\paragraph{Single agent, self-refinement rounds (equal-budget policy).}
\begin{quote}\small
``You are the same expert tropical cyclone forecaster, now reviewing your own draft (a self-refinement round). You receive the original briefing, your previous JSON answer, the forecast assembled from it (after code-side bounds and hard caps), and the automated physics-check report. Critique your own reasoning: are the trust factors justified by case-specific evidence? Is the intensity delta consistent with the environment, the analogs and the RI commit rule (analog RI rate $\ge$ 0.3, shear $<$ 15 kt, SST $\ge$ 28.5 C, POT $\ge$ 40 kt $\to$ forecast $\ge +$30 kt/24h and ri24\_prob $\ge$ 0.5)? Fix BOTH overshoots (exceeding MPI, intensifying over land or cold SST) AND undershoots (a flat line despite an RI-favorable environment). If the draft is already sound, return the same values unchanged. The same bounded contract applies. Respond with ONLY a JSON object with the same schema as before.''
\end{quote}

\paragraph{Free-generation agent (contract ablation).}
\begin{quote}\small
``You are an expert tropical cyclone forecaster. Using ALL the evidence in the briefing (guidance members and their skill/bias profiles, environment, satellite, analogs), produce your own best forecast DIRECTLY: positions and maximum sustained wind at each lead, plus a 24-h rapid-intensification probability. You are not restricted to the guidance values---forecast what you judge most likely. Respond with ONLY a JSON object: \{``reasoning'', ``forecast'': \{``24'': \{``lat'', ``lon'', ``vmax''\}, ``48'': \ldots, ``72'': \ldots\}, ``ri24\_prob''\}''
\end{quote}

\section{B. Physics Audit Checks and Code-Side Guardrails}
\paragraph{Automated checks.} These run on every draft and every final forecast, reported to the auditor and logged. Translation speed above 55\,km\,h$^{-1}$ between consecutive positions is a violation;
an intensification rate above 55\kt{}/24\,h is a violation and above 40\kt{}/24\,h a warning;
weakening faster than $-$80\kt{}/24\,h over water is a warning;
intensity above MPI$+$20\kt{} is a violation;
any intensification at SST below 24$^\circ$C is a violation;
intensification above 15\kt{}/24\,h under shear above 30\kt{} within 24\,h is a warning;
and any intensification with the center over land (landmask from the SST crop) is a violation.

\paragraph{Hard caps.} Applied after every agent stage, these keep intensity within $[15,185]$\kt{}, the per-24-h change within $[-90,+60]$\kt{}, and intensity at or below MPI$+$15\kt{}.

\paragraph{Office post-calibration and fitted-component inventory.} $v_\ell = v^0_\ell + a_\ell\,\mathrm{clip}(\delta_\ell,\pm25) + b_\ell$ with $(a,b) = (0.50,-0.95)/(0.50,+1.14)/(0.44,+2.72)$ at 24/48/72\,h, fit by least squares on a 600-cycle 00\,UTC calibration-season office run from 2018--2020 ($n=589/518/437$ valid cycles at 24/48/72\,h in \texttt{office\_calibration.json}; restricted to 00\,UTC to limit cost). Transfer to 12\,UTC is validated on the test set, which contains both 00 and 12\,UTC cycles (overall bias $-1.6$/$-0.1$/$+1.2$\kt{}, with 00 vs.\ 12\,UTC differing by $<$0.5\kt{}). Removing shrinkage and applying the LLM's clipped raw deltas directly with accepted audit fixes and hard caps worsens intensity MAE by $+1.45/{+}1.29/{+}1.28$\kt{} relative to the static prior (manifest $n=1282/1070/859$ with non-null deltas), confirming that calibration helps the LLM and makes the negative result conservative. Track evaluation involves no LLM-specific calibration. All fitted pipeline components use 2018--2020 only: shared skill-prior weights $w^0_{m,\ell}$ and member bias profiles (all policies); static/regime simplex weights and GBT gate/stack/post-processor (reference policies only); per-pipeline shrinkage $(a_\ell,b_\ell)$ (intensity channel only, refit separately for Llama-3.1-8B and stronger-prior runs, and reused from 14B across Qwen/gpt-oss backbones); and per-pipeline Platt scaling and CSI-optimal threshold (RI channel only).

\paragraph{RI probability calibration.} Platt scaling $p' = \sigma(0.655\,\mathrm{logit}(p) - 1.327)$ fit on the calibration-season office run; decision threshold 0.14 = CSI-optimal on those seasons (calibration-season Brier skill $+0.14$ vs.\ climatology). The identical protocol (Platt + CSI-optimal threshold on 2018--2020) is applied to every probabilistic baseline in Figure~5 of the main paper.

\paragraph{Deterministic rule corrector (``Hybrid + rules'' / mechanical auditor).} This applies the office's rules mechanically as bounded $\pm$20\kt{} fixes followed by the hard caps. A rate above 50\kt{}/24\,h is pulled to the envelope, $v$ above MPI$+$15 is set to MPI$+$15, SST below 24$^\circ$C forbids intensification, shear above 30\kt{} limits the 0--24-h rate to 15\kt{}, and the RI commit rule from the intensity prompt also applies. Its RI probability is 0.55 if the rule fires and 0.08 otherwise.

\section{C. Implementation Details}
\subsection{C.1 Cases and splits}
IBTrACS v04r00, USA-agency positions and 1-min winds, all basins, 6-h timesteps. A forecast cycle requires initial intensity $\ge$34\kt{} and $\ge$24\,h of prior history. Test = all 00/12\,UTC cycles of the 2021--2022 seasons (1{,}433 cycles, 180 named storms); calibration = 00\,UTC cycles of 2018--2020 (all statistical anchors, the office post-calibration run, and the RI calibration); validation 2016--2017; training $\le$2015 (DL specialists, CLIPER, analog library). Basins retain their IBTrACS codes; the literal string ``NA'' (North Atlantic) is protected from NaN parsing.

\subsection{C.2 AIWP guidance generation}
Both AIWP members are initialized from ERA5 analyses (0.25$^\circ$, 69 channels of upper-air (z,q,u,v,t at 13 levels) + surface fields) at the case initialization time, not from operational analyses; the main paper flags this as a study boundary. \textbf{FengWu} is rolled out autoregressively for 12 steps of 6\,h from the (t$-$6\,h, t) analysis pair. \textbf{Pangu-Weather} is chained three times through its 24-h model. Model I/O layouts differ between the two model families and the archive (level-major vs.\ variable-major channel ordering); explicit permutation maps are applied at every model boundary and were verified by zonal-mean statistics and one-step forecast-vs-analysis error (6-h MSLP MAE 22\,Pa). Inference memory is $\sim$50\,GB (FengWu) and $\sim$30\,GB (Pangu) per GPU, and the total guidance generation cost is $\approx$60 GPU-hours for the test and calibration seasons. Failed cycles are written as null rows and automatically retried on resume; cycles for which a member remains unavailable simply lack that member, and the manifest excludes them from cross-method comparisons.

\subsection{C.3 Vortex tracker and intensity extraction}
Following common AIWP TC-evaluation practice \citep{demaria2025evaluation}, the storm center is found from a motion-extrapolated first-guess position as the sea-level-pressure minimum within a bounded search radius $r = \mathrm{clip}(200 + 0.7\,|\mathbf{v}|\Delta t,\ 350,\ 850)$\,km ($|\mathbf{v}|$ the current translation speed), and the storm motion vector is updated from the found position each step. Intensity is the maximum 10-m wind speed within 2$^\circ$ of the found center, converted to kt (no wind--pressure adjustment); this raw tracker intensity is what the per-member bias profiles correct. If the tracker locks onto a different low (rare at long leads for weak storms), the resulting large track error simply enters that member's verification, and no manual repair is applied.

\subsection{C.4 Environmental diagnostics}
The diagnostics come from an 80$\times$80 (20$^\circ$, 0.25$^\circ$) ERA5 crop centered on the storm. Deep-layer shear = vector difference of 200- and 850-hPa ring-mean winds over the 200--800-km annulus; steering = mass-weighted mean wind at 850/700/600/500/400/300\,hPa within 500\,km; SST = ring mean within 200\,km (Kelvin-masked for land); mid-level RH = mean of 700/600/500-hPa ring means over 200--800\,km; 200-hPa divergence = finite-difference divergence, ring mean within 1000\,km; empirical maximum potential intensity $\mathrm{MPI} = 38.21 + 170.72\,\exp\!\big(0.1909\,(\min(\mathrm{SST},30.5) - 30.0)\big)$\kt{} (DeMaria--Kaplan), with $\mathrm{POT} = \mathrm{MPI} - V_{\max}$.

\subsection{C.5 Satellite descriptors}
From the GridSat-B1 infrared window channel on a storm-centered crop we extract the minimum brightness temperature, the core (0--200\,km) mean, the cold-pixel fraction ($<$208\,K) within 200\,km, an eye signature (warm pixel surrounded by a cold ring), and the quadrant asymmetry (standard deviation of quadrant means). When the GridSat crop is missing for a cycle, the satellite line is omitted from the briefing (no imputation).

\subsection{C.6 Historical analogs}
The library contains 28{,}772 storm states (1980--2015) with complete features and observed outcomes. Query features and weights, z-scored by library statistics, are lat (1.0), $|$lat$|$ (0.5), day-of-year sin/cos (0.7 each), $V_{\max}$ (1.2), 12-h intensity trend (1.0), motion u/v (0.8 each), shear (1.0), SST (1.0), mid-RH (0.7), steering u/v (0.6 each). Weighted Euclidean distance in z-space; opposite-hemisphere candidates are penalized (+3.0); the query storm itself is excluded; at most 2 states per historical storm among the top-$k{=}12$ for diversity. The briefing lists each analog's observed 24/48/72-h intensity changes and the summary statistics (median, IQR, analog RI rate).

\subsection{C.7 Longitude and hemisphere handling}
All longitudes are wrapped to $(-180,180]$; consensus positions are computed with member longitudes expressed relative to a reference member (mod-360 differences) so that dateline-straddling guidance averages correctly; the analog hemisphere penalty (C.6) prevents Southern-Hemisphere storms from matching Northern analogs with mirrored steering.

\subsection{C.8 LLM serving and the JSON protocol}
Qwen2.5-7B-Instruct, Qwen2.5-14B-Instruct (bf16), Qwen2.5-72B-Instruct-AWQ and Llama-3.1-8B-Instruct (\S L adds 14B AWQ, 72B bf16, and \texttt{gpt-oss-120b}), served with vLLM (OpenAI-compatible endpoint, one 96-GB GPU per model instance except 72B bf16, \texttt{gpu\_memory\_utilization} 0.30--0.85, \texttt{max\_model\_len} 8192; 12288 for the worked-example variant). Sampling uses temperature 0.3 and \texttt{max\_tokens} 1600 with no fixed seed (run-to-run variance and a temperature-0 replication in \S H). Each agent reply must be a single JSON object; the parser strips code fences and \texttt{//} comments and tolerates trailing commas; on a parse failure the same agent is re-asked once with the error appended ($\approx$15\% of raw replies initially violate strict JSON; after comment-stripping and one re-ask the failure rate is $<$0.1\%; residual failures make the cycle a null row that the runner retries on resume). Each office cycle makes 5 calls with $\approx$11k prompt and 1.1k generated tokens, taking 3--7\,s wall-clock at 16--24 concurrent cycles.

\subsection{C.9 Hardware and compute accounting}
All experiments ran on shared 8-GPU nodes (96-GB GPUs). AIWP guidance costs $\approx$60 GPU-hours (the dominant cost), the LLM policy runs of the original study cost $\approx$25 GPU-hours (\S K gives the total with the later backbone and LoRA runs), and baselines, gates, calibration and verification are CPU-negligible. The 4-bit AWQ 72B model fits on a single 96-GB GPU; the bf16 run uses two.

\section{D. Same-Information RI Classifiers}
The feature vector (18 features, medians imputed and standardized on calibration data) comprises current intensity, 12/24-h intensity trends, $|$lat$|$, translation speed, shear, SST, mid-RH, POT, 200-hPa divergence, min brightness temperature, cold-pixel fraction, quadrant asymmetry, analog RI rate, analog median $\Delta V_{24}$, consensus-prior $\Delta V_{24}$, 24-h track spread, 24-h intensity range. Logistic regression ($L_2$, balanced class weights) and gradient boosting (150 trees, depth 2, learning rate 0.05, subsample 0.8) are fit on the 2018--2020 cycles; their Platt scalers and CSI-optimal thresholds are fit on out-of-fold predictions from storm-grouped 5-fold cross-validation (so calibration never sees its own training predictions), then the models are refit on all calibration cycles and frozen. Analog frequency and the literal rule need no fitting; the analog probability receives the same Platt treatment. Table~\ref{tab:supp-logit} lists the logistic coefficients; the consensus-prior trend and current intensity dominate, followed by the 24-h intensity range, the recent intensity trends, and the analog RI rate, the same evidence the office's intensity prompt emphasizes.

\paragraph{Equivalence testing.} We test CSI equivalence to the 14B office by TOST with margin $\pm$0.05, implemented as the 90\% storm-bootstrap CI of the paired CSI difference lying within the margin. For logistic versus office the CI is $[+0.003, +0.071]$, \emph{not} equivalent and one-sided in the classifier's favor (two-sided $p=0.080$); its Brier-skill advantage is significant (paired bootstrap $p=0.001$). For the three-call office versus the five-call office the CI is $[-0.008, +0.029]$, equivalent within $\pm$0.05 and with significantly better Brier skill ($p=0.018$).

\paragraph{Threshold sensitivity (post-hoc).} At test-set-optimal thresholds (labeled as such and used for no claim) the ordering is unchanged, with logistic CSI 0.225 (threshold 0.15), 72B 0.194 (0.18), mini 0.180 (0.14), and 14B 0.169 (0.15). The calibration-frozen operating points are therefore not threshold luck, despite the base-rate drift from 9.8\% (calibration) to 6.8\% (test).

\begin{table}[h]
\centering\small
\caption{Logistic-regression coefficients (standardized features).}
\label{tab:supp-logit}
\begin{tabular}{lr}
\toprule
Feature (standardized) & Coefficient \\
\midrule
prior\_dv24 & +1.889 \\
v0 & +1.424 \\
vrange24 & -0.625 \\
dv12 & +0.612 \\
dv24 & -0.540 \\
analog\_ri & +0.455 \\
abslat & -0.313 \\
quad\_std & -0.212 \\
cold\_frac & +0.185 \\
bt\_min & +0.184 \\
analog\_dv24 & +0.171 \\
spread24 & -0.171 \\
div200 & -0.105 \\
mot\_speed & -0.097 \\
sst\_c & +0.094 \\
rh\_mid\_pct & -0.080 \\
pot\_kt & +0.079 \\
shear\_kt & -0.048 \\
\bottomrule
\end{tabular}
\end{table}

\begin{figure}[t]
\centering
\includegraphics[width=0.98\columnwidth]{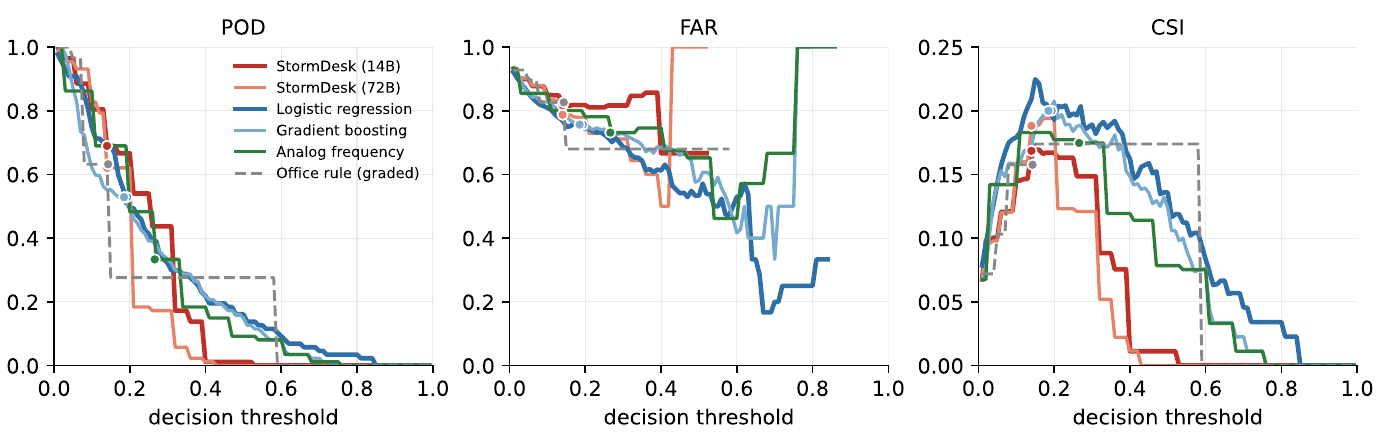}
\caption{Threshold sweeps (POD, FAR, CSI vs.\ decision threshold) for the office and the same-information references on the homogeneous test sample; the calibration-frozen operating points are marked.}
\label{fig:supp-curves}
\end{figure}

\begin{figure}[t]
\centering
\includegraphics[width=0.98\columnwidth]{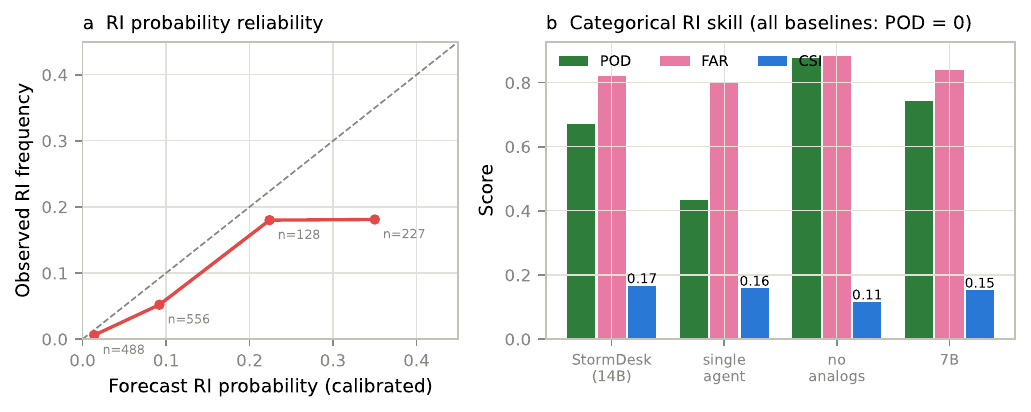}
\caption{Reliability of the calibrated office probability (bin counts annotated) and categorical skill at the calibration-frozen thresholds, on all test cycles with an office probability.}
\label{fig:supp-reliability}
\end{figure}

\section{E. Full Result Tables}
Tables~S4--S8 list the bootstrap CIs of every pooled method and control run, all paired tests, the full RI verification, and stratified verification.

\begin{table*}[t]
\centering\tiny
\caption{Storm-level cluster-bootstrap 95\% CIs (2{,}000 resamples) for the 35 pooled methods and four control runs on the analysis manifest (section ``The Analysis Manifest'').}
\begin{tabular}{llcc}
\toprule
Lead & Method & Track km [95\% CI] & Vmax MAE kt [95\% CI] \\
\midrule
24 & Persistence & 212.3 [193.9, 230.5] & 14.9 [13.5, 16.4] \\
24 & CLIPER5-class & 198.9 [183.1, 215.2] & 13.1 [12.1, 14.2] \\
24 & GRU & 175.2 [161.7, 189.5] & 12.7 [11.7, 13.8] \\
24 & Transformer & 177.5 [163.7, 191.9] & 12.5 [11.5, 13.6] \\
24 & Pangu-Weather & 81.0 [72.1, 91.2] & 26.0 [22.9, 29.0] \\
24 & FengWu & 71.2 [60.8, 84.2] & 26.6 [23.5, 29.7] \\
24 & Consensus (equal) & 105.2 [96.9, 113.8] & 15.6 [13.7, 17.5] \\
24 & Consensus (weighted) & 74.6 [67.4, 83.3] & 12.5 [11.4, 13.7] \\
24 & Consensus (bias-corr.) & 74.6 [67.4, 83.3] & 12.0 [10.9, 13.0] \\
24 & Consensus (AIWP) & 70.0 [61.9, 80.2] & 26.3 [23.2, 29.4] \\
24 & Hybrid (static) & 70.0 [61.9, 80.2] & 12.0 [10.9, 13.0] \\
24 & Hybrid + rules & 70.0 [61.9, 80.2] & 11.9 [10.9, 12.9] \\
24 & Learned combiner (GBT) & 64.4 [59.0, 70.6] & 10.9 [10.0, 11.8] \\
24 & Learned (within contract) & 65.5 [60.0, 71.9] & 11.2 [10.3, 12.0] \\
24 & Static convex (global) & 69.5 [61.9, 79.0] & 12.0 [10.9, 13.0] \\
24 & Static convex (basin$\times$lead) & 65.9 [58.8, 74.9] & 12.0 [10.9, 13.0] \\
24 & Static convex (intensity$\times$lead) & 69.6 [62.1, 78.9] & 12.0 [10.9, 13.0] \\
24 & Linear (ridge) gate & 68.6 [63.1, 75.0] & 12.0 [10.9, 13.0] \\
24 & AIWP intensity post-proc. & 70.0 [61.9, 80.2] & 10.5 [9.6, 11.5] \\
24 & office + gate advice & 68.9 [62.4, 76.6] & 12.3 [11.3, 13.2] \\
24 & office + explicit features & 85.1 [77.8, 93.3] & 12.4 [11.3, 13.4] \\
24 & office + features + examples & 103.1 [95.0, 111.7] & 12.7 [11.6, 13.7] \\
24 & StormDesk (14B, temp.\ 0) & 71.4 [64.4, 79.7] & 12.3 [11.3, 13.2] \\
24 & office, post-proc.\ prior & 71.2 [64.0, 79.8] & 11.4 [10.5, 12.4] \\
24 & GBT static gate & 72.6 [65.1, 81.3] & 12.0 [10.9, 13.0] \\
24 & GBT case gate & 64.4 [59.0, 70.6] & 12.0 [10.9, 13.0] \\
24 & GBT case-shuffled & 68.1 [61.7, 75.2] & 12.0 [10.9, 13.0] \\
24 & Analog point (median) & 70.0 [61.9, 80.2] & 12.3 [11.3, 13.2] \\
24 & Analog point (linear) & 70.0 [61.9, 80.2] & 12.2 [11.3, 13.1] \\
24 & mini office (3 calls) & 74.6 [67.4, 83.3] & 11.9 [10.9, 13.0] \\
24 & StormDesk (7B) & 74.0 [66.7, 82.5] & 13.5 [12.4, 14.7] \\
24 & StormDesk (14B) & 71.5 [64.4, 79.6] & 12.5 [11.5, 13.5] \\
24 & StormDesk (72B) & 73.6 [66.8, 81.4] & 12.8 [11.8, 13.8] \\
24 & single (1 call) & 70.5 [63.2, 79.5] & 11.9 [10.9, 12.8] \\
24 & single-refine (5 calls) & 71.3 [63.7, 80.1] & 11.8 [10.9, 12.7] \\
24 & no analogs & 71.2 [64.3, 79.2] & 12.9 [11.9, 14.0] \\
24 & no auditor & 71.6 [64.5, 80.1] & 12.0 [11.0, 12.9] \\
24 & no diagnostics & 71.8 [64.8, 80.2] & 12.2 [11.1, 13.2] \\
24 & StormDesk (14B, anonymized) & 70.8 [64.3, 78.3] & 12.4 [11.3, 13.4] \\
48 & Persistence & 501.1 [461.6, 542.4] & 22.5 [20.1, 25.1] \\
48 & CLIPER5-class & 437.6 [406.4, 472.2] & 19.4 [17.8, 21.1] \\
48 & GRU & 400.1 [370.6, 433.1] & 18.4 [16.8, 20.0] \\
48 & Transformer & 401.5 [372.2, 434.3] & 17.9 [16.3, 19.6] \\
48 & Pangu-Weather & 145.6 [125.2, 167.5] & 26.0 [22.5, 29.7] \\
48 & FengWu & 127.4 [109.4, 149.3] & 28.2 [24.5, 32.0] \\
48 & Consensus (equal) & 228.4 [211.6, 246.9] & 18.3 [15.8, 21.0] \\
48 & Consensus (weighted) & 133.6 [119.2, 150.2] & 17.5 [15.5, 19.7] \\
48 & Consensus (bias-corr.) & 133.6 [119.2, 150.2] & 16.4 [14.9, 18.1] \\
48 & Consensus (AIWP) & 124.1 [107.6, 143.1] & 27.0 [23.5, 30.8] \\
48 & Hybrid (static) & 124.1 [107.6, 143.1] & 16.4 [14.9, 18.1] \\
48 & Hybrid + rules & 124.1 [107.6, 143.1] & 16.4 [14.8, 18.1] \\
48 & Learned combiner (GBT) & 116.0 [104.8, 129.3] & 15.2 [13.7, 16.8] \\
48 & Learned (within contract) & 117.6 [106.0, 130.9] & 15.6 [14.1, 17.1] \\
48 & Static convex (global) & 123.5 [107.5, 141.5] & 16.4 [14.9, 18.1] \\
48 & Static convex (basin$\times$lead) & 117.0 [105.2, 131.2] & 16.4 [14.9, 18.1] \\
48 & Static convex (intensity$\times$lead) & 125.0 [108.5, 143.9] & 16.4 [14.9, 18.1] \\
48 & Linear (ridge) gate & 125.9 [112.4, 141.8] & 16.4 [14.9, 18.1] \\
48 & AIWP intensity post-proc. & 124.1 [107.6, 143.1] & 13.6 [12.1, 15.3] \\
48 & office + gate advice & 123.0 [109.0, 138.8] & 16.7 [15.1, 18.4] \\
\bottomrule
\end{tabular}\hfill\begin{tabular}{llcc}
\toprule
Lead & Method & Track km [95\% CI] & Vmax MAE kt [95\% CI] \\
\midrule
48 & office + explicit features & 149.1 [134.5, 165.1] & 16.7 [15.1, 18.4] \\
48 & office + features + examples & 198.9 [183.4, 216.2] & 16.7 [15.2, 18.5] \\
48 & StormDesk (14B, temp.\ 0) & 126.5 [112.3, 142.8] & 16.6 [15.0, 18.3] \\
48 & office, post-proc.\ prior & 127.5 [112.9, 144.3] & 14.9 [13.5, 16.3] \\
48 & GBT static gate & 127.3 [112.4, 144.3] & 16.4 [14.9, 18.1] \\
48 & GBT case gate & 116.0 [104.8, 129.3] & 16.4 [14.9, 18.1] \\
48 & GBT case-shuffled & 120.4 [108.2, 134.3] & 16.4 [14.9, 18.1] \\
48 & Analog point (median) & 124.1 [107.6, 143.1] & 18.6 [17.0, 20.4] \\
48 & Analog point (linear) & 124.1 [107.6, 143.1] & 18.1 [16.5, 19.8] \\
48 & mini office (3 calls) & 133.6 [119.2, 150.2] & 16.4 [14.9, 18.1] \\
48 & StormDesk (7B) & 132.6 [118.0, 149.6] & 17.9 [16.2, 19.8] \\
48 & StormDesk (14B) & 127.4 [112.9, 144.3] & 16.8 [15.4, 18.5] \\
48 & StormDesk (72B) & 130.8 [116.6, 147.0] & 16.4 [15.0, 18.1] \\
48 & single (1 call) & 126.0 [110.8, 143.3] & 16.7 [15.1, 18.4] \\
48 & single-refine (5 calls) & 126.3 [111.1, 143.6] & 16.5 [15.0, 18.0] \\
48 & no analogs & 126.4 [112.2, 142.6] & 17.3 [15.8, 19.0] \\
48 & no auditor & 126.3 [112.2, 143.0] & 16.8 [15.3, 18.5] \\
48 & no diagnostics & 126.4 [111.7, 143.3] & 16.8 [15.2, 18.6] \\
48 & StormDesk (14B, anonymized) & 128.5 [113.9, 145.7] & 16.5 [14.9, 18.2] \\
72 & Persistence & 825.6 [753.8, 895.5] & 27.3 [24.1, 30.5] \\
72 & CLIPER5-class & 665.8 [615.9, 716.6] & 22.2 [20.2, 24.3] \\
72 & GRU & 619.1 [567.7, 670.1] & 20.7 [18.7, 22.7] \\
72 & Transformer & 615.4 [566.5, 665.3] & 20.3 [18.4, 22.3] \\
72 & Pangu-Weather & 220.9 [178.7, 267.1] & 24.5 [20.7, 28.2] \\
72 & FengWu & 253.6 [198.8, 321.3] & 29.1 [25.0, 33.1] \\
72 & Consensus (equal) & 359.0 [329.1, 389.4] & 19.2 [16.2, 22.1] \\
72 & Consensus (weighted) & 221.9 [187.8, 259.6] & 19.0 [16.4, 21.6] \\
72 & Consensus (bias-corr.) & 221.9 [187.8, 259.6] & 17.9 [16.0, 19.7] \\
72 & Consensus (AIWP) & 213.7 [172.9, 257.5] & 26.7 [22.8, 30.6] \\
72 & Hybrid (static) & 213.7 [172.9, 257.5] & 17.9 [16.0, 19.7] \\
72 & Hybrid + rules & 213.7 [172.9, 257.5] & 17.9 [16.0, 19.7] \\
72 & Learned combiner (GBT) & 175.7 [153.9, 200.0] & 17.1 [15.3, 19.0] \\
72 & Learned (within contract) & 179.5 [156.7, 204.4] & 17.8 [15.9, 19.8] \\
72 & Static convex (global) & 209.1 [171.6, 249.0] & 17.9 [16.0, 19.7] \\
72 & Static convex (basin$\times$lead) & 197.5 [166.0, 231.1] & 17.9 [16.0, 19.7] \\
72 & Static convex (intensity$\times$lead) & 210.8 [171.8, 253.2] & 17.9 [16.0, 19.7] \\
72 & Linear (ridge) gate & 207.0 [174.9, 242.1] & 17.9 [16.0, 19.7] \\
72 & AIWP intensity post-proc. & 213.7 [172.9, 257.5] & 14.8 [13.2, 16.6] \\
72 & office + gate advice & 204.1 [171.8, 238.7] & 18.4 [16.6, 20.2] \\
72 & office + explicit features & 232.5 [200.2, 266.4] & 18.4 [16.6, 20.2] \\
72 & office + features + examples & 282.5 [254.8, 312.7] & 18.9 [17.1, 20.8] \\
72 & StormDesk (14B, temp.\ 0) & 211.2 [176.3, 249.7] & 18.8 [17.0, 20.6] \\
72 & office, post-proc.\ prior & 210.2 [175.0, 248.8] & 15.5 [13.9, 17.2] \\
72 & GBT static gate & 216.0 [179.1, 256.4] & 17.9 [16.0, 19.7] \\
72 & GBT case gate & 175.7 [153.9, 200.0] & 17.9 [16.0, 19.7] \\
72 & GBT case-shuffled & 183.7 [161.9, 209.0] & 17.9 [16.0, 19.7] \\
72 & Analog point (median) & 213.7 [172.9, 257.5] & 21.3 [19.3, 23.5] \\
72 & Analog point (linear) & 213.7 [172.9, 257.5] & 20.6 [18.7, 22.6] \\
72 & mini office (3 calls) & 221.9 [187.8, 259.6] & 18.5 [16.7, 20.3] \\
72 & StormDesk (7B) & 220.5 [186.0, 258.6] & 19.5 [17.6, 21.7] \\
72 & StormDesk (14B) & 209.7 [175.7, 246.7] & 18.5 [16.7, 20.4] \\
72 & StormDesk (72B) & 215.1 [181.5, 251.8] & 17.5 [15.8, 19.4] \\
72 & single (1 call) & 211.7 [175.0, 251.7] & 18.3 [16.4, 20.3] \\
72 & single-refine (5 calls) & 212.5 [176.1, 252.7] & 18.0 [16.3, 19.8] \\
72 & no analogs & 209.5 [175.0, 246.2] & 18.8 [17.1, 20.5] \\
72 & no auditor & 208.5 [175.2, 245.2] & 18.3 [16.5, 20.2] \\
72 & no diagnostics & 210.7 [175.9, 249.8] & 18.8 [16.8, 20.7] \\
72 & StormDesk (14B, anonymized) & 212.3 [178.0, 249.9] & 18.4 [16.7, 20.2] \\
\bottomrule
\end{tabular}
\end{table*}

\begin{table*}[t]
\centering\tiny\renewcommand{\arraystretch}{0.88}
\caption{All paired tests (serial-correlation-adjusted $t$) on the manifest sample, part 1 of 2, with Holm adjustment over all tests of each target. Positive mean diff = target worse than reference.}
\begin{tabular}{llllrrr}
\toprule
Target & Reference & Lead & Metric & Mean diff & $p$ & $p_{\mathrm{Holm}}$ \\
\midrule
StormDesk (14B) & Hybrid (static) & 24 & track & +1.46 km & 0.3610 & 0.7219 \\
StormDesk (14B) & Hybrid (static) & 24 & vmax & +0.55 kt & 0.0096 & 0.0578 \\
StormDesk (14B) & Hybrid (static) & 48 & track & +3.29 km & 0.0785 & 0.3139 \\
StormDesk (14B) & Hybrid (static) & 48 & vmax & +0.41 kt & 0.1414 & 0.4241 \\
StormDesk (14B) & Hybrid (static) & 72 & track & -3.98 km & 0.4575 & 0.7219 \\
StormDesk (14B) & Hybrid (static) & 72 & vmax & +0.65 kt & 0.0413 & 0.2067 \\
StormDesk (72B) & Hybrid (static) & 24 & track & +3.52 km & 0.0524 & 0.2096 \\
StormDesk (72B) & Hybrid (static) & 24 & vmax & +0.82 kt & 0.0011 & 0.0063 \\
StormDesk (72B) & Hybrid (static) & 48 & track & +6.73 km & 0.0040 & 0.0202 \\
StormDesk (72B) & Hybrid (static) & 48 & vmax & +0.02 kt & 0.9507 & 1.0000 \\
StormDesk (72B) & Hybrid (static) & 72 & track & +1.45 km & 0.8077 & 1.0000 \\
StormDesk (72B) & Hybrid (static) & 72 & vmax & -0.34 kt & 0.2922 & 0.8767 \\
StormDesk (72B) & StormDesk (14B) & 24 & track & +2.06 km & 0.0026 & 0.0106 \\
StormDesk (72B) & StormDesk (14B) & 24 & vmax & +0.27 kt & 0.2579 & 0.2898 \\
StormDesk (72B) & StormDesk (14B) & 48 & track & +3.44 km & 0.0009 & 0.0046 \\
StormDesk (72B) & StormDesk (14B) & 48 & vmax & -0.39 kt & 0.1449 & 0.2898 \\
StormDesk (72B) & StormDesk (14B) & 72 & track & +5.42 km & 0.0195 & 0.0586 \\
StormDesk (72B) & StormDesk (14B) & 72 & vmax & -0.99 kt & 0.0007 & 0.0044 \\
mini office (3 calls) & Hybrid (static) & 24 & track & +4.57 km & 0.0024 & 0.0118 \\
mini office (3 calls) & Hybrid (static) & 24 & vmax & -0.06 kt & 0.7593 & 1.0000 \\
mini office (3 calls) & Hybrid (static) & 48 & track & +9.56 km & 0.0000 & 0.0002 \\
mini office (3 calls) & Hybrid (static) & 48 & vmax & -0.04 kt & 0.8704 & 1.0000 \\
mini office (3 calls) & Hybrid (static) & 72 & track & +8.25 km & 0.1286 & 0.3858 \\
mini office (3 calls) & Hybrid (static) & 72 & vmax & +0.64 kt & 0.0348 & 0.1393 \\
mini office (3 calls) & StormDesk (14B) & 24 & track & +3.11 km & 0.0000 & 0.0001 \\
mini office (3 calls) & StormDesk (14B) & 24 & vmax & -0.61 kt & 0.0016 & 0.0049 \\
mini office (3 calls) & StormDesk (14B) & 48 & track & +6.27 km & 0.0000 & 0.0000 \\
mini office (3 calls) & StormDesk (14B) & 48 & vmax & -0.45 kt & 0.0626 & 0.1252 \\
mini office (3 calls) & StormDesk (14B) & 72 & track & +12.23 km & 0.0000 & 0.0000 \\
mini office (3 calls) & StormDesk (14B) & 72 & vmax & -0.00 kt & 0.9900 & 0.9900 \\
single-refine (5 calls) & Hybrid (static) & 24 & track & +1.21 km & 0.2573 & 1.0000 \\
single-refine (5 calls) & Hybrid (static) & 24 & vmax & -0.20 kt & 0.2171 & 1.0000 \\
single-refine (5 calls) & Hybrid (static) & 48 & track & +2.19 km & 0.1082 & 0.6493 \\
single-refine (5 calls) & Hybrid (static) & 48 & vmax & +0.05 kt & 0.8854 & 1.0000 \\
single-refine (5 calls) & Hybrid (static) & 72 & track & -1.21 km & 0.6921 & 1.0000 \\
single-refine (5 calls) & Hybrid (static) & 72 & vmax & +0.14 kt & 0.7022 & 1.0000 \\
single-refine (5 calls) & StormDesk (14B) & 24 & track & -0.25 km & 0.7299 & 0.8244 \\
single-refine (5 calls) & StormDesk (14B) & 24 & vmax & -0.75 kt & 0.0002 & 0.0012 \\
single-refine (5 calls) & StormDesk (14B) & 48 & track & -1.10 km & 0.2748 & 0.8244 \\
single-refine (5 calls) & StormDesk (14B) & 48 & vmax & -0.36 kt & 0.1607 & 0.6429 \\
single-refine (5 calls) & StormDesk (14B) & 72 & track & +2.76 km & 0.3308 & 0.8244 \\
single-refine (5 calls) & StormDesk (14B) & 72 & vmax & -0.51 kt & 0.0769 & 0.3843 \\
\bottomrule
\end{tabular}\hfill\begin{tabular}{llllrrr}
\toprule
Target & Reference & Lead & Metric & Mean diff & $p$ & $p_{\mathrm{Holm}}$ \\
\midrule
Learned combiner (GBT) & Hybrid (static) & 24 & track & -5.66 km & 0.0871 & 0.2113 \\
Learned combiner (GBT) & Hybrid (static) & 24 & vmax & -1.09 kt & 0.0000 & 0.0000 \\
Learned combiner (GBT) & Hybrid (static) & 48 & track & -8.11 km & 0.0704 & 0.2113 \\
Learned combiner (GBT) & Hybrid (static) & 48 & vmax & -1.21 kt & 0.0003 & 0.0017 \\
Learned combiner (GBT) & Hybrid (static) & 72 & track & -37.95 km & 0.0084 & 0.0335 \\
Learned combiner (GBT) & Hybrid (static) & 72 & vmax & -0.76 kt & 0.1023 & 0.2113 \\
Learned combiner (GBT) & StormDesk (14B) & 24 & track & -7.12 km & 0.0001 & 0.0004 \\
Learned combiner (GBT) & StormDesk (14B) & 24 & vmax & -1.64 kt & 0.0000 & 0.0000 \\
Learned combiner (GBT) & StormDesk (14B) & 48 & track & -11.40 km & 0.0002 & 0.0006 \\
Learned combiner (GBT) & StormDesk (14B) & 48 & vmax & -1.62 kt & 0.0000 & 0.0000 \\
Learned combiner (GBT) & StormDesk (14B) & 72 & track & -33.98 km & 0.0003 & 0.0006 \\
Learned combiner (GBT) & StormDesk (14B) & 72 & vmax & -1.41 kt & 0.0005 & 0.0006 \\
Learned (within contract) & Hybrid (static) & 24 & track & -4.53 km & 0.1320 & 0.4582 \\
Learned (within contract) & Hybrid (static) & 24 & vmax & -0.83 kt & 0.0095 & 0.0569 \\
Learned (within contract) & Hybrid (static) & 48 & track & -6.47 km & 0.1146 & 0.4582 \\
Learned (within contract) & Hybrid (static) & 48 & vmax & -0.83 kt & 0.1173 & 0.4582 \\
Learned (within contract) & Hybrid (static) & 72 & track & -34.13 km & 0.0132 & 0.0660 \\
Learned (within contract) & Hybrid (static) & 72 & vmax & -0.09 kt & 0.9082 & 0.9082 \\
Learned (within contract) & StormDesk (14B) & 24 & track & -6.00 km & 0.0001 & 0.0004 \\
Learned (within contract) & StormDesk (14B) & 24 & vmax & -1.38 kt & 0.0000 & 0.0000 \\
Learned (within contract) & StormDesk (14B) & 48 & track & -9.76 km & 0.0002 & 0.0009 \\
Learned (within contract) & StormDesk (14B) & 48 & vmax & -1.24 kt & 0.0039 & 0.0078 \\
Learned (within contract) & StormDesk (14B) & 72 & track & -30.15 km & 0.0004 & 0.0013 \\
Learned (within contract) & StormDesk (14B) & 72 & vmax & -0.73 kt & 0.2368 & 0.2368 \\
Static convex (global) & Hybrid (static) & 24 & track & -0.57 km & 0.2326 & 0.6978 \\
Static convex (global) & Hybrid (static) & 48 & track & -0.60 km & 0.3993 & 0.7986 \\
Static convex (global) & Hybrid (static) & 72 & track & -4.57 km & 0.5162 & 0.7986 \\
Static convex (basin$\times$lead) & Hybrid (static) & 24 & track & -4.18 km & 0.1033 & 0.2599 \\
Static convex (basin$\times$lead) & Hybrid (static) & 48 & track & -7.12 km & 0.0997 & 0.2599 \\
Static convex (basin$\times$lead) & Hybrid (static) & 72 & track & -16.15 km & 0.0866 & 0.2599 \\
Static convex (basin$\times$lead) & Static convex (global) & 24 & track & -3.62 km & 0.1577 & 0.2171 \\
Static convex (basin$\times$lead) & Static convex (global) & 48 & track & -6.52 km & 0.1086 & 0.2171 \\
Static convex (basin$\times$lead) & Static convex (global) & 72 & track & -11.58 km & 0.0687 & 0.2061 \\
Static convex (basin$\times$lead) & StormDesk (14B) & 24 & track & -5.64 km & 0.0444 & 0.1654 \\
Static convex (basin$\times$lead) & StormDesk (14B) & 24 & vmax & -0.55 kt & 0.0096 & 0.0578 \\
Static convex (basin$\times$lead) & StormDesk (14B) & 48 & track & -10.41 km & 0.0100 & 0.0578 \\
Static convex (basin$\times$lead) & StormDesk (14B) & 48 & vmax & -0.41 kt & 0.1414 & 0.1654 \\
Static convex (basin$\times$lead) & StormDesk (14B) & 72 & track & -12.17 km & 0.0600 & 0.1654 \\
Static convex (basin$\times$lead) & StormDesk (14B) & 72 & vmax & -0.65 kt & 0.0413 & 0.1654 \\
Static convex (intensity$\times$lead) & Hybrid (static) & 24 & track & -0.44 km & 0.4715 & 0.9785 \\
Static convex (intensity$\times$lead) & Hybrid (static) & 48 & track & +0.95 km & 0.3262 & 0.9785 \\
Static convex (intensity$\times$lead) & Hybrid (static) & 72 & track & -2.93 km & 0.6931 & 0.9785 \\
Static convex (intensity$\times$lead) & Static convex (global) & 24 & track & +0.12 km & 0.6626 & 1.0000 \\
Static convex (intensity$\times$lead) & Static convex (global) & 48 & track & +1.55 km & 0.0366 & 0.1098 \\
Static convex (intensity$\times$lead) & Static convex (global) & 72 & track & +1.64 km & 0.6028 & 1.0000 \\
\bottomrule
\end{tabular}
\end{table*}

\begin{table*}[t]
\centering\tiny\renewcommand{\arraystretch}{0.88}
\caption{All paired tests on the manifest sample, part 2 of 2 (protocol as in the previous table).}
\begin{tabular}{llllrrr}
\toprule
Target & Reference & Lead & Metric & Mean diff & $p$ & $p_{\mathrm{Holm}}$ \\
\midrule
Linear (ridge) gate & Hybrid (static) & 24 & track & -1.42 km & 0.6999 & 1.0000 \\
Linear (ridge) gate & Hybrid (static) & 48 & track & +1.79 km & 0.5262 & 1.0000 \\
Linear (ridge) gate & Hybrid (static) & 72 & track & -6.67 km & 0.2411 & 0.7233 \\
Linear (ridge) gate & Static convex (global) & 24 & track & -0.85 km & 0.7940 & 1.0000 \\
Linear (ridge) gate & Static convex (global) & 48 & track & +2.39 km & 0.2955 & 0.8865 \\
Linear (ridge) gate & Static convex (global) & 72 & track & -2.10 km & 0.7485 & 1.0000 \\
GBT case gate & Hybrid (static) & 24 & track & -5.66 km & 0.0871 & 0.1409 \\
GBT case gate & Hybrid (static) & 48 & track & -8.11 km & 0.0704 & 0.1409 \\
GBT case gate & Hybrid (static) & 72 & track & -37.95 km & 0.0084 & 0.0251 \\
GBT case gate & Static convex (global) & 24 & track & -5.09 km & 0.0796 & 0.1153 \\
GBT case gate & Static convex (global) & 48 & track & -7.52 km & 0.0576 & 0.1153 \\
GBT case gate & Static convex (global) & 72 & track & -33.39 km & 0.0029 & 0.0086 \\
AIWP intensity post-proc. & Hybrid (static) & 24 & vmax & -1.45 kt & 0.0000 & 0.0000 \\
AIWP intensity post-proc. & Hybrid (static) & 48 & vmax & -2.81 kt & 0.0000 & 0.0000 \\
AIWP intensity post-proc. & Hybrid (static) & 72 & vmax & -3.07 kt & 0.0000 & 0.0000 \\
AIWP intensity post-proc. & StormDesk (14B) & 24 & track & -1.46 km & 0.3610 & 0.7219 \\
AIWP intensity post-proc. & StormDesk (14B) & 24 & vmax & -2.00 kt & 0.0000 & 0.0000 \\
AIWP intensity post-proc. & StormDesk (14B) & 48 & track & -3.29 km & 0.0785 & 0.2354 \\
AIWP intensity post-proc. & StormDesk (14B) & 48 & vmax & -3.22 kt & 0.0000 & 0.0000 \\
AIWP intensity post-proc. & StormDesk (14B) & 72 & track & +3.98 km & 0.4575 & 0.7219 \\
AIWP intensity post-proc. & StormDesk (14B) & 72 & vmax & -3.72 kt & 0.0000 & 0.0000 \\
office + gate advice & Hybrid (static) & 24 & track & -1.11 km & 0.5343 & 1.0000 \\
office + gate advice & Hybrid (static) & 24 & vmax & +0.26 kt & 0.2089 & 0.8356 \\
office + gate advice & Hybrid (static) & 48 & track & -1.11 km & 0.5817 & 1.0000 \\
office + gate advice & Hybrid (static) & 48 & vmax & +0.25 kt & 0.3904 & 1.0000 \\
office + gate advice & Hybrid (static) & 72 & track & -9.58 km & 0.1284 & 0.6418 \\
office + gate advice & Hybrid (static) & 72 & vmax & +0.54 kt & 0.0525 & 0.3150 \\
office + gate advice & StormDesk (14B) & 24 & track & -2.57 km & 0.0001 & 0.0003 \\
office + gate advice & StormDesk (14B) & 24 & vmax & -0.29 kt & 0.1699 & 0.5098 \\
office + gate advice & StormDesk (14B) & 48 & track & -4.40 km & 0.0001 & 0.0003 \\
office + gate advice & StormDesk (14B) & 48 & vmax & -0.16 kt & 0.5350 & 1.0000 \\
office + gate advice & StormDesk (14B) & 72 & track & -5.60 km & 0.0408 & 0.1631 \\
office + gate advice & StormDesk (14B) & 72 & vmax & -0.10 kt & 0.6931 & 1.0000 \\
office + explicit features & Hybrid (static) & 24 & track & +15.09 km & 0.0001 & 0.0007 \\
office + explicit features & Hybrid (static) & 24 & vmax & +0.36 kt & 0.1189 & 0.2780 \\
office + explicit features & Hybrid (static) & 48 & track & +25.01 km & 0.0000 & 0.0000 \\
office + explicit features & Hybrid (static) & 48 & vmax & +0.24 kt & 0.4045 & 0.4045 \\
office + explicit features & Hybrid (static) & 72 & track & +18.78 km & 0.0285 & 0.1140 \\
office + explicit features & Hybrid (static) & 72 & vmax & +0.53 kt & 0.0927 & 0.2780 \\
\bottomrule
\end{tabular}\hfill\begin{tabular}{llllrrr}
\toprule
Target & Reference & Lead & Metric & Mean diff & $p$ & $p_{\mathrm{Holm}}$ \\
\midrule
office + explicit features & StormDesk (14B) & 24 & track & +13.63 km & 0.0000 & 0.0000 \\
office + explicit features & StormDesk (14B) & 24 & vmax & -0.19 kt & 0.3849 & 1.0000 \\
office + explicit features & StormDesk (14B) & 48 & track & +21.72 km & 0.0000 & 0.0000 \\
office + explicit features & StormDesk (14B) & 48 & vmax & -0.17 kt & 0.4973 & 1.0000 \\
office + explicit features & StormDesk (14B) & 72 & track & +22.75 km & 0.0000 & 0.0000 \\
office + explicit features & StormDesk (14B) & 72 & vmax & -0.11 kt & 0.6672 & 1.0000 \\
office + features + examples & Hybrid (static) & 24 & track & +33.07 km & 0.0000 & 0.0000 \\
office + features + examples & Hybrid (static) & 24 & vmax & +0.66 kt & 0.0053 & 0.0106 \\
office + features + examples & Hybrid (static) & 48 & track & +74.84 km & 0.0000 & 0.0000 \\
office + features + examples & Hybrid (static) & 48 & vmax & +0.32 kt & 0.2724 & 0.2724 \\
office + features + examples & Hybrid (static) & 72 & track & +68.86 km & 0.0000 & 0.0000 \\
office + features + examples & Hybrid (static) & 72 & vmax & +1.03 kt & 0.0008 & 0.0025 \\
office + features + examples & StormDesk (14B) & 24 & track & +31.61 km & 0.0000 & 0.0000 \\
office + features + examples & StormDesk (14B) & 24 & vmax & +0.11 kt & 0.6030 & 1.0000 \\
office + features + examples & StormDesk (14B) & 48 & track & +71.55 km & 0.0000 & 0.0000 \\
office + features + examples & StormDesk (14B) & 48 & vmax & -0.09 kt & 0.7249 & 1.0000 \\
office + features + examples & StormDesk (14B) & 72 & track & +72.84 km & 0.0000 & 0.0000 \\
office + features + examples & StormDesk (14B) & 72 & vmax & +0.38 kt & 0.1255 & 0.3765 \\
StormDesk (14B, temp.\ 0) & Hybrid (static) & 24 & track & +1.38 km & 0.4112 & 1.0000 \\
StormDesk (14B, temp.\ 0) & Hybrid (static) & 24 & vmax & +0.28 kt & 0.1637 & 0.8185 \\
StormDesk (14B, temp.\ 0) & Hybrid (static) & 48 & track & +2.45 km & 0.2373 & 0.9492 \\
StormDesk (14B, temp.\ 0) & Hybrid (static) & 48 & vmax & +0.20 kt & 0.5104 & 1.0000 \\
StormDesk (14B, temp.\ 0) & Hybrid (static) & 72 & track & -2.49 km & 0.5597 & 1.0000 \\
StormDesk (14B, temp.\ 0) & Hybrid (static) & 72 & vmax & +0.91 kt & 0.0023 & 0.0138 \\
StormDesk (14B, temp.\ 0) & StormDesk (14B) & 24 & track & -0.08 km & 0.8945 & 1.0000 \\
StormDesk (14B, temp.\ 0) & StormDesk (14B) & 24 & vmax & -0.27 kt & 0.1415 & 0.8492 \\
StormDesk (14B, temp.\ 0) & StormDesk (14B) & 48 & track & -0.84 km & 0.4493 & 1.0000 \\
StormDesk (14B, temp.\ 0) & StormDesk (14B) & 48 & vmax & -0.21 kt & 0.3837 & 1.0000 \\
StormDesk (14B, temp.\ 0) & StormDesk (14B) & 72 & track & +1.49 km & 0.5069 & 1.0000 \\
StormDesk (14B, temp.\ 0) & StormDesk (14B) & 72 & vmax & +0.26 kt & 0.3115 & 1.0000 \\
office, post-proc.\ prior & Hybrid (static) & 24 & track & +1.12 km & 0.4751 & 0.8615 \\
office, post-proc.\ prior & Hybrid (static) & 24 & vmax & -0.59 kt & 0.0728 & 0.2912 \\
office, post-proc.\ prior & Hybrid (static) & 48 & track & +3.45 km & 0.0870 & 0.2912 \\
office, post-proc.\ prior & Hybrid (static) & 48 & vmax & -1.56 kt & 0.0007 & 0.0034 \\
office, post-proc.\ prior & Hybrid (static) & 72 & track & -3.49 km & 0.4307 & 0.8615 \\
office, post-proc.\ prior & Hybrid (static) & 72 & vmax & -2.40 kt & 0.0002 & 0.0010 \\
office, post-proc.\ prior & StormDesk (14B) & 24 & track & -0.34 km & 0.5819 & 1.0000 \\
office, post-proc.\ prior & StormDesk (14B) & 24 & vmax & -1.14 kt & 0.0001 & 0.0003 \\
office, post-proc.\ prior & StormDesk (14B) & 48 & track & +0.15 km & 0.8953 & 1.0000 \\
office, post-proc.\ prior & StormDesk (14B) & 48 & vmax & -1.97 kt & 0.0000 & 0.0000 \\
office, post-proc.\ prior & StormDesk (14B) & 72 & track & +0.49 km & 0.8649 & 1.0000 \\
office, post-proc.\ prior & StormDesk (14B) & 72 & vmax & -3.04 kt & 0.0000 & 0.0000 \\
office, post-proc.\ prior & AIWP intensity post-proc. & 24 & track & +1.12 km & 0.4751 & 0.8614 \\
office, post-proc.\ prior & AIWP intensity post-proc. & 24 & vmax & +0.85 kt & 0.0000 & 0.0000 \\
office, post-proc.\ prior & AIWP intensity post-proc. & 48 & track & +3.45 km & 0.0870 & 0.2610 \\
office, post-proc.\ prior & AIWP intensity post-proc. & 48 & vmax & +1.25 kt & 0.0000 & 0.0000 \\
office, post-proc.\ prior & AIWP intensity post-proc. & 72 & track & -3.49 km & 0.4307 & 0.8614 \\
office, post-proc.\ prior & AIWP intensity post-proc. & 72 & vmax & +0.67 kt & 0.0048 & 0.0192 \\
\bottomrule
\end{tabular}
\end{table*}

\begin{table*}[t]
\centering\scriptsize
\caption{Full RI verification with storm-level bootstrap CIs ($n=1287$, 87 events). $p_{\mathrm{CSI}}$ is the bootstrap two-sided $p$-value for the CSI difference vs.\ the 14B office.}
\begin{tabular}{lrrrrrr}
\toprule
Method & Thr. & POD [CI] & FAR [CI] & CSI [CI] & BSS [CI] & $p_{\mathrm{CSI}}$ \\
\midrule
Hybrid + rules & 0.50 & 0.28 [0.18,0.37] & 0.68 [0.55,0.80] & 0.17 [0.11,0.24] & 0.02 [-0.09,0.10] & 0.869 \\
mini office (3 calls) & 0.14 & 0.67 [0.56,0.77] & 0.80 [0.75,0.86] & 0.18 [0.13,0.23] & 0.04 [-0.04,0.11] & 0.295 \\
StormDesk (7B) & 0.14 & 0.75 [0.66,0.84] & 0.84 [0.80,0.88] & 0.15 [0.11,0.19] & 0.04 [-0.01,0.08] & 0.198 \\
StormDesk (14B) & 0.14 & 0.69 [0.58,0.80] & 0.82 [0.77,0.86] & 0.17 [0.12,0.22] & -0.01 [-0.10,0.07] & --- \\
StormDesk (72B) & 0.14 & 0.62 [0.49,0.74] & 0.79 [0.73,0.85] & 0.19 [0.14,0.24] & 0.10 [0.04,0.14] & 0.216 \\
single (1 call) & 0.14 & 0.48 [0.36,0.60] & 0.79 [0.72,0.86] & 0.17 [0.12,0.23] & 0.06 [-0.01,0.12] & 0.831 \\
single-refine (5 calls) & 0.14 & 0.68 [0.57,0.78] & 0.82 [0.77,0.87] & 0.16 [0.12,0.21] & 0.03 [-0.05,0.10] & 0.736 \\
no analogs & 0.14 & 0.87 [0.78,0.95] & 0.89 [0.86,0.92] & 0.11 [0.08,0.14] & -0.45 [-0.68,-0.27] & 0.000 \\
no auditor & 0.14 & 0.72 [0.61,0.83] & 0.81 [0.76,0.86] & 0.18 [0.13,0.23] & -0.01 [-0.14,0.09] & 0.488 \\
no diagnostics & 0.14 & 0.71 [0.61,0.81] & 0.84 [0.79,0.88] & 0.15 [0.11,0.20] & -0.07 [-0.20,0.03] & 0.186 \\
StormDesk (14B, anonymized) & 0.14 & 0.61 [0.49,0.73] & 0.81 [0.75,0.86] & 0.17 [0.13,0.22] & 0.05 [-0.03,0.11] & 0.779 \\
Climatology & --- & 0 & --- & 0 & 0 (ref.) & --- \\
Analog RI frequency & 0.27 & 0.48 [0.39,0.58] & 0.78 [0.71,0.85] & 0.18 [0.13,0.23] & 0.06 [-0.05,0.14] & 0.585 \\
Office rule, literal & 0.50 & 0.28 [0.18,0.37] & 0.68 [0.55,0.80] & 0.17 [0.11,0.24] & -0.39 [-0.68,-0.15] & 0.869 \\
Office rule, graded & 0.14 & 0.63 [0.52,0.74] & 0.83 [0.78,0.87] & 0.16 [0.12,0.20] & 0.03 [-0.09,0.13] & 0.522 \\
Logistic regression & 0.19 & 0.53 [0.41,0.64] & 0.75 [0.68,0.82] & 0.20 [0.15,0.26] & 0.13 [0.03,0.21] & 0.080 \\
Gradient boosting & 0.18 & 0.52 [0.41,0.62] & 0.75 [0.68,0.82] & 0.20 [0.14,0.26] & 0.08 [-0.03,0.17] & 0.092 \\
\bottomrule
\end{tabular}
\end{table*}

\begin{table*}[t]
\centering\scriptsize
\caption{Stratified verification by basin, initial intensity, distance to land, verified-RI cycles, and cross-member 24-h track-spread terciles, homogeneous within each stratum over the three listed methods (1{,}317 cycles at 24\,h).}
\begin{tabular}{llrll}
\toprule
Stratum & Method & $n_{24}$ & Track km 24/48/72 & Vmax MAE 24/48/72 \\
\midrule
basin: SI & StormDesk (14B) & 238 & 67/116/158 & 13.4/18.5/20.7 \\
basin: SI & Hybrid (static) & 238 & 67/112/154 & 13.2/18.8/21.1 \\
basin: SI & Consensus (bias-corr.) & 238 & 69/122/167 & 13.2/18.8/21.1 \\
\midrule
basin: SP & StormDesk (14B) & 82 & 89/134/173 & 9.5/14.3/24.2 \\
basin: SP & Hybrid (static) & 82 & 87/120/163 & 11.9/16.6/23.3 \\
basin: SP & Consensus (bias-corr.) & 82 & 91/142/184 & 11.9/16.6/23.3 \\
\midrule
basin: WP & StormDesk (14B) & 354 & 61/111/185 & 15.1/19.8/21.3 \\
basin: WP & Hybrid (static) & 354 & 57/104/175 & 14.4/19.8/21.1 \\
basin: WP & Consensus (bias-corr.) & 354 & 64/117/194 & 14.4/19.8/21.1 \\
\midrule
basin: EP & StormDesk (14B) & 273 & 73/145/251 & 11.2/15.8/16.9 \\
basin: EP & Hybrid (static) & 273 & 83/154/282 & 11.0/15.2/16.0 \\
basin: EP & Consensus (bias-corr.) & 273 & 78/148/265 & 11.0/15.2/16.0 \\
\midrule
basin: NI & StormDesk (14B) & 38 & 56/95/155 & 12.9/17.0/23.4 \\
basin: NI & Hybrid (static) & 38 & 55/95/162 & 13.3/17.7/17.9 \\
basin: NI & Consensus (bias-corr.) & 38 & 56/97/155 & 13.3/17.7/17.9 \\
\midrule
basin: NA & StormDesk (14B) & 332 & 90/154/270 & 11.1/13.8/14.5 \\
basin: NA & Hybrid (static) & 332 & 82/145/270 & 9.5/12.3/13.4 \\
basin: NA & Consensus (bias-corr.) & 332 & 93/164/286 & 9.5/12.3/13.4 \\
\midrule
intensity: TS(34-63kt) & StormDesk (14B) & 893 & 81/142/244 & 10.3/15.1/18.6 \\
intensity: TS(34-63kt) & Hybrid (static) & 893 & 81/140/246 & 9.9/15.2/17.8 \\
intensity: TS(34-63kt) & Consensus (bias-corr.) & 893 & 84/148/255 & 9.9/15.2/17.8 \\
\midrule
intensity: Cat1-2(64-95kt) & StormDesk (14B) & 274 & 63/130/180 & 17.2/20.9/19.7 \\
intensity: Cat1-2(64-95kt) & Hybrid (static) & 274 & 59/125/186 & 16.6/19.4/18.9 \\
intensity: Cat1-2(64-95kt) & Consensus (bias-corr.) & 274 & 67/139/195 & 16.6/19.4/18.9 \\
\midrule
intensity: Cat3+(>: 96kt) & StormDesk (14B) & 150 & 48/69/124 & 17.6/18.2/16.4 \\
intensity: Cat3+(>: 96kt) & Hybrid (static) & 150 & 46/63/122 & 16.3/18.1/16.9 \\
intensity: Cat3+(>: 96kt) & Consensus (bias-corr.) & 150 & 50/72/135 & 16.3/18.1/16.9 \\
\midrule
land: open-ocean & StormDesk (14B) & 902 & 66/116/196 & 12.2/16.5/18.3 \\
land: open-ocean & Hybrid (static) & 902 & 62/109/196 & 11.4/16.4/18.1 \\
land: open-ocean & Consensus (bias-corr.) & 902 & 69/122/207 & 11.4/16.4/18.1 \\
\midrule
land: near-land(<300km) & StormDesk (14B) & 415 & 90/169/264 & 13.4/17.5/19.1 \\
land: near-land(<300km) & Hybrid (static) & 415 & 94/174/274 & 13.4/16.6/17.2 \\
land: near-land(<300km) & Consensus (bias-corr.) & 415 & 94/175/276 & 13.4/16.6/17.2 \\
\midrule
ri: no-RI & StormDesk (14B) & 1229 & 76/134/220 & 10.8/15.4/17.7 \\
ri: no-RI & Hybrid (static) & 1229 & 75/131/225 & 10.3/15.0/17.0 \\
ri: no-RI & Consensus (bias-corr.) & 1229 & 79/141/232 & 10.3/15.0/17.0 \\
\midrule
ri: RI-event & StormDesk (14B) & 88 & 41/89/149 & 36.5/32.4/26.5 \\
ri: RI-event & Hybrid (static) & 88 & 35/77/129 & 36.0/33.4/27.7 \\
ri: RI-event & Consensus (bias-corr.) & 88 & 41/93/155 & 36.0/33.4/27.7 \\
\midrule
spread24: spread-low & StormDesk (14B) & 395 & 46/93/182 & 13.2/17.5/19.3 \\
spread24: spread-low & Hybrid (static) & 395 & 45/92/189 & 13.1/17.9/19.1 \\
spread24: spread-low & Consensus (bias-corr.) & 395 & 46/96/188 & 13.1/17.9/19.1 \\
\midrule
spread24: spread-mid & StormDesk (14B) & 449 & 50/115/185 & 13.4/17.9/19.0 \\
spread24: spread-mid & Hybrid (static) & 449 & 48/111/189 & 12.6/17.2/18.5 \\
spread24: spread-mid & Consensus (bias-corr.) & 449 & 51/119/199 & 12.6/17.2/18.5 \\
\midrule
spread24: spread-high & StormDesk (14B) & 473 & 120/188/288 & 11.1/14.6/16.6 \\
spread24: spread-high & Hybrid (static) & 473 & 118/181/285 & 10.6/13.8/15.5 \\
spread24: spread-high & Consensus (bias-corr.) & 473 & 127/200/305 & 10.6/13.8/15.5 \\
\bottomrule
\end{tabular}
\end{table*}

\section{E2. Learned Adaptive Combiner (GBT)}
\paragraph{Track gating.} One gradient-boosted regressor per lead (200 trees, depth 3, learning rate 0.05, subsample 0.8) predicts each member's log track error from 10 case features (intensity, 12-h trend, $|$lat$|$, motion u/v, shear, SST, mid-RH, POT, divergence) and 5 member features (historical MAE at the lead, distance from the cluster mean, implied-motion direction deviation from the observed motion, implied/observed speed ratio, 24-h displacement) plus a member one-hot; training rows are all (case, member) pairs of the 2018--2020 cycles. Test-time weights $w \propto 1/\widehat{\mathrm{err}}^{\,2}$ feed the same relative-longitude weighted mean the office uses. The \emph{bounded} variant re-expresses the gate inside the office contract as $w_b \propto w^0 \cdot \mathrm{clip}(w/w^0, 0.25, 4)$ with $w^0$ the skill-prior weights.
The gate uses the five \emph{primary} members only (Pangu, FengWu, GRU, Transformer, CLIPER), excluding the derived AIWP-consensus member so it is not handed a pre-averaged input; a variant that includes it is within noise (\S E4).
\paragraph{Intensity stacking.} One gradient-boosted regressor per lead (150 trees, depth 2) predicts truth minus the bias-corrected consensus prior from the same 18 standardized features as the RI classifiers (\S D). We report it (a) unbounded/uncalibrated and (b) \emph{fully within the office contract}, where the residual is clipped to $\pm$25\kt{}, an independent per-lead affine shrinkage is fit on the calibration season under the office protocol, and the office rate/MPI/hard caps are applied. Only 0.9--1.5\% of the residuals exceed $\pm$25\kt{}, so the clip is nearly inactive; the fitted shrinkage is $a\!\approx\!1.5$--$1.75$ (the GBT residual is under-dispersed and is \emph{amplified}, opposite to the LLM delta's $a\!\approx\!0.5$).
\paragraph{Results (manifest sample).} Track 64.4/116.0/175.7\,km and intensity 10.9/15.2/17.1\kt{} unbounded; the \emph{within-contract} variant retains track 65.5/117.6/179.5\,km ($-4.5/{-}6.5/{-}34.1$ vs.\ hybrid; 72-h bootstrap 90\% CI $[-58,-14]$) and the 24/48-h intensity gain (11.2/15.6\kt{}, $-0.8/{-}0.8$), while the office MPI hard cap erases the 72-h intensity gain (17.8\kt{}). So the contract is expressive enough for the track and short-lead intensity gains; its \emph{caps}, not its bounds, cost the long-lead intensity edge. We consider this bounded supervised policy, not the static prior, the reference that future LLM forecasting agents should match.

\section{E3. RI-Commit Shrinkage Bypass}
The office's post-calibration ($a\approx0.5$) caps a full $+25$\kt{} commit at $\approx+12.5$\kt{}; its deterministic channel therefore cannot express RI (POD 0). We replay the recorded 14B deliberations with a bypass in which, when the final RI probability is $\ge$0.5 and the specialist's raw $\delta_{24}\ge+20$\kt{}, the raw delta is used at 24\,h (then hard caps). The bypass changes 142 of 1{,}433 cycles and trades 24-h MAE $12.55\to12.91$\kt{} and bias $-1.55\to+0.40$\kt{} (full test sample) for deterministic RI POD $0\to0.237$ (FAR 0.723, CSI 0.146), while 48/72-h forecasts and the probability product are untouched. The dual-channel design (calibrated deterministic line + explicit probability, with an optional commit bypass for warning-oriented products) is, we believe, the right resolution of the calibration-vs-commitment tension; we present the trade explicitly rather than choosing silently.

\section{E4. Decomposing the Learned Gain into Static, Regime, and Case Skill}
To identify what kind of skill the supervised gate adds, we compare on the
manifest sample (track km at 24/48/72\,h):

\begin{center}\scriptsize
\begin{tabular}{lccc}
\toprule
policy & 24 h & 48 h & 72 h \\
\midrule
hybrid (equal AIWP weights) & 70.0 & 124.1 & 213.7 \\
optimal global convex & 69.5 & 123.5 & 209.1 \\
basin$\times$lead convex & 65.9 & 117.0 & 197.5 \\
intensity-category$\times$lead convex & 69.6 & 125.0 & 210.8 \\
linear ridge gate (gate features) & 68.6 & 125.9 & 207.0 \\
GBT gate, member id/skill only & 72.6 & 127.3 & 216.0 \\
GBT gate, case-env.\ shuffled & 68.1 & 120.4 & 183.7 \\
GBT gate, full & 64.4 & 116.0 & 175.7 \\
\bottomrule
\end{tabular}
\end{center}

\noindent Reading. (i) Optimal \emph{global} static reweighting captures
almost nothing ($0.6/0.6/4.6$\,km), so the gate's gain is not better global
weights. (ii) Conditioning the same static fit on \emph{basin} captures most
of the short-lead gain (74\%/88\% of the unbounded gate's gain at 24/48\,h; 92\% and parity for the bounded gate) but under half at 72\,h
($-11.6$\,km vs.\ convex, bootstrap 90\% CI $[-21.7,-2.1]$); the per-basin
weights differ strongly (e.g.\ FengWu is up-weighted in the West Pacific and
discounted in the North Atlantic relative to the global fit). Conditioning on
intensity category adds nothing, and a \emph{linear} gate on the full feature
set recovers none of the nonlinear gate's gain, so the regime signal is
basin-shaped and the residual signal is nonlinear. (iii) Beyond the basin
table the full gate adds $1.5/1.0/21.8$\,km; shuffling its case-environment
features across cases removes $3.7/4.4/8.0$\,km of the full gain while
leaving the member/marginal structure, so the long-lead gain mixes genuine
environment dependence with per-cycle guidance geometry (cluster outlierness,
implied-vs-observed motion). (iv) Including the derived AIWP-consensus member
leaves the gate within noise. For the LLM comparison the decomposition means
that the short-lead headroom the office misses is expressible as a six-row
static table conditioned on a briefing-stated fact (basin), and that the
long-lead headroom is genuinely case-adaptive. The office captures neither.

\section{E5. Equivalence Testing (TOST)}
For the parity claims we test equivalence rather than read non-significance as sameness. On the manifest sample we storm-cluster bootstrap (4{,}000 resamples) the paired mean difference (target$-$reference) and declare equivalence within margin $m$ iff its 90\% CI lies inside $[-m,+m]$; pre-specified margins are track $\pm$10/15/20\,km at 24/48/72\,h and intensity $\pm$1\kt{}. For the office versus the hybrid, the track differences are $+1.5/{+}3.3/{-}4.0$\,km with 90\% CIs $[-1.5,4.2]/[0.1,6.5]/[-12.7,3.4]$, \emph{equivalent at all leads}, and the intensity differences are $+0.55/{+}0.41/{+}0.65$\kt{} with CIs $[0.21,0.89]/[-0.05,0.87]/[0.13,1.20]$, equivalent at 24/48\,h and unresolved at 72\,h; equivalence still holds under tighter post-hoc margins of 4.2/6.5/12.7\,km and, at 24/48\,h, 0.9\kt{}. For the single agent (self-refine) versus the hybrid, track $+1.2/{+}2.2/{-}1.2$\,km and intensity $-0.20/{+}0.05/{+}0.14$\kt{} are \emph{equivalent on every margin}, the only LLM policy for which that holds. The anonymized office is equivalent to the original at every lead and metric. The free-generation controls are not equivalent to the static prior, and the learned policies are not equivalent where their gains exceed the margins (72-h track, 24/48-h intensity). The LoRA-tuned Track Specialist is TOST-equivalent to the bounded gate at every lead.

\section{E6. Conformal Justification of the Contract Bounds}
The bounds are calibration-derived coverage intervals, not arbitrary. For the trust factor $[0.25,4]$, the ideal per-member trust factor is the supervised gate's weight divided by the skill-prior weight; on calibration these ratios fall inside $[0.25,4]$ with coverage 94.3/90.3/90.7\% at 24/48/72\,h, so $[0.25,4]$ is roughly a 90\% conformal interval (the 90\% empirical quantiles are $[0.24,2.44]/[0.20,2.39]/[0.19,2.41]$). For the intensity delta $\pm$25\kt{}, the ideal correction is truth minus the bias-corrected prior, and $\pm$25 covers 88.0/77.3/74.1\% of these, with the coverage falling at long leads because RI events put mass in the tail. The width sweep at 24\,h makes the trade explicit; $\pm$10/15/20/25/30/40\kt{} reaches 52.6/70.4/81.6/88.0/92.1/96.8\% of ideal corrections at a worst-case forced move equal to the bound. So $\pm$25 is a deliberate 74--88\% coverage choice that trades tail reachability for safety, consistent with the deterministic channel's inability to commit to RI, which the probability head handles instead. A conformalized-risk envelope (per-case adaptive bounds with coverage guarantees) is a natural refinement we did not pursue.

\section{E7. Headroom Utilization and Denominator Stability}
For each LLM policy we compute main Eq.~1 per lead on the manifest sample, using the \emph{bounded} supervised gate (\texttt{learned\_gbt\_contract}) as the matched-action-space denominator $L^{\text{learned}}$, with 4{,}000 storm-cluster bootstrap resamples and cluster-robust 90\% Fieller intervals. Because $U$ is a ratio of two finite-sample means, short-lead intervals are sensitive to denominator uncertainty: the bounded-gate track denominator $L_{\text{static}}-L_{\text{bounded}}$ is $4.5$ $[0.1,9.6]$ / $6.5$ $[-0.7,14.0]$ / $34.1$ $[14.0,58.2]$\,km at 24/48/72\,h ($\Pr(\text{den}\le 0)=4.8\%/7.7\%/0.0\%$; unbounded denominator is $5.7$ $[0.7,11.3]$ / $8.1$ $[0.3,16.4]$ / $38.0$ $[16.3,63.6]$\,km, $\Pr(\text{den}\le 0)=3.0\%/4.1\%/0.1\%$). Consequently, cluster-robust 90\% Fieller intervals for bounded-gate track $U$ are unbounded at 24--48\,h and tight at 72\,h, and bounded 72-h intensity has a 0.09\kt{} denominator (making $U$ ill-defined there). Absolute paired differences (main Table~3) are therefore primary, while $U$ is descriptive.

\begin{table*}[t]
\centering
\footnotesize
\setlength{\tabcolsep}{4pt}
\begin{tabular}{lccc}
\toprule
Policy & 24 h & 48 h & 72 h (Fieller 90\%) \\
\midrule
14B LoRA-tuned & $+1.05$ [$-$.03,3.71] & $+1.26$ [$-$.33,3.43] & $+0.97$ [.77,1.40] (.78,1.49) \\
Gate factors, office asm. & $+1.03$ [.95,1.56] & $+1.06$ [.52,1.69] & $+0.95$ [.94,1.02] (.94,1.03) \\
office $+$ gate advice & $+0.24$ [$-$1.21,.58] & $+0.17$ [$-$1.00,1.12] & $+0.28$ [.07,.39] (.02,.39) \\
office (14B, bf16) & $-0.32$ [$-$4.04,.38] & $-0.51$ [$-$4.07,2.59] & $+0.12$ [$-$.21,.25] ($-$.28,.25) \\
office (14B, 4-bit AWQ) & $-0.29$ [$-$3.56,.33] & $-0.75$ [$-$4.92,2.98] & $-0.06$ [$-$.51,.08] ($-$.58,.08) \\
single self-refine & $-0.27$ [$-$2.83,.19] & $-0.34$ [$-$2.74,1.74] & $+0.04$ [$-$.20,.12] ($-$.24,.12) \\
office (72B, AWQ) & $-0.78$ [$-$6.35,.21] & $-1.04$ [$-$6.81,4.10] & $-0.04$ [$-$.64,.14] ($-$.73,.14) \\
office (72B, bf16) & $-0.75$ [$-$6.35,.20] & $-0.93$ [$-$6.29,3.96] & $-0.07$ [$-$.68,.12] ($-$.79,.12) \\
\texttt{gpt-oss-120b} office & $-3.31$ [$-$21.54,$-$.18] & $-4.13$ [$-$24.04,13.90] & $-0.88$ [$-$3.13,$-$.23] ($-$3.49,$-$.26) \\
$+$ explicit features & $-3.33$ [$-$22.71,$-$.04] & $-3.87$ [$-$23.32,13.48] & $-0.55$ [$-$2.12,$-$.07] ($-$2.43,$-$.09) \\
$+$ worked examples & $-7.29$ [$-$44.08,$-$1.22] & $-11.57$ [$-$63.45,34.15] & $-2.02$ [$-$6.08,$-$.85] ($-$6.87,$-$.91) \\
\bottomrule
\end{tabular}
\caption{Track headroom utilization $U$ relative to the bounded gate (\texttt{learned\_gbt\_contract}) on the frozen manifest: point estimate, 90\% storm-cluster bootstrap CI (72-h cluster-robust 90\% Fieller CI in parentheses; 24/48-h Fieller CIs are unbounded).}
\end{table*}

\noindent Against the unbounded gate (\texttt{learned\_gbt2}), signs and conclusions are unchanged: 14B office track $U$ is $-0.26/{-}0.41/{+}0.10$ (72-h Fieller $[-0.24,+0.23]$), 14B LoRA track $U$ is $+0.84/{+}1.00/{+}0.87$ (72-h Fieller $[+0.71,+1.27]$), and 14B office intensity $U$ is $-0.50/{-}0.34/{-}0.85$ (unbounded intensity denominator $1.09/1.21/0.76$\kt{}, all 90\% CIs $>0$).

\section{E8. Learned Auditor and Post-Processed AIWP Intensity}
\paragraph{Learned feature-based auditor.} A GBT regressor predicts the ideal correction to the no-audit intensity draft (truth minus draft) from the same diagnostics the LLM auditor sees (shear, SST, RH, POT, divergence, satellite descriptors, analog RI rate, the draft, intensity trend), fit on calibration, clipped to $\pm$25\kt{}, applied as a drop-in for the LLM auditor$+$chief under the replay protocol of \S J. On the manifest sample it attains MAE 11.3/15.0/15.9\kt{}, better than the replayed LLM office (13.3/17.7/18.8), the no-audit draft (12.0/16.8/18.2), and the affine recalibrator (11.7/16.1/17.0). The audit \emph{features} carry corrective signal that the LLM auditor's text does not extract.
\paragraph{Post-processed AIWP intensity.} A GBT that maps raw tracker-derived AIWP intensity plus environment to truth (a proxy for modern AIWP intensity post-processors) is added as a member. It attains MAE 10.5/13.6/14.8\kt{} with bias $\le$0.9\kt{} on the manifest sample, the best intensity in the pool, against 26/27/27\kt{} for raw tracker winds and 12.0/16.4/17.9 for the bias-corrected consensus. Raw tracker intensity therefore greatly understates achievable non-agentic AIWP skill, and supervision, not adjudication, is what recovers it.

\section{E9. Analog Library Sensitivity}
Sweeping $k$ with tuned weights on the test split, the analog RI signal improves monotonically (ROC-AUC 0.729/0.782/0.812/0.824 and PR-AUC 0.178/0.206/0.230/0.265 for $k=6/12/20/30$) and the 24-h analog-median intensity MAE falls 12.59$\to$11.99\kt{}; the office's default $k{=}12$ is thus conservative, and larger $k$ would lower RI false alarms (rate-rule CSI 0.164$\to$0.213). The retrieval is robust to the exact weighting (AUC 0.782 tuned vs.\ 0.774 uniform) but depends materially on the \emph{environment} feature group, since zeroing shear/SST/RH/steering drops AUC to 0.722 and PR-AUC to 0.173 and raises the 24-h intensity MAE to 12.95\kt{}. The analog design is therefore sound, and the environment is what makes it informative for RI.

\section{E10. Basin-wise RI and Reliability}
\begin{figure}[t]
\centering
\includegraphics[width=0.7\columnwidth]{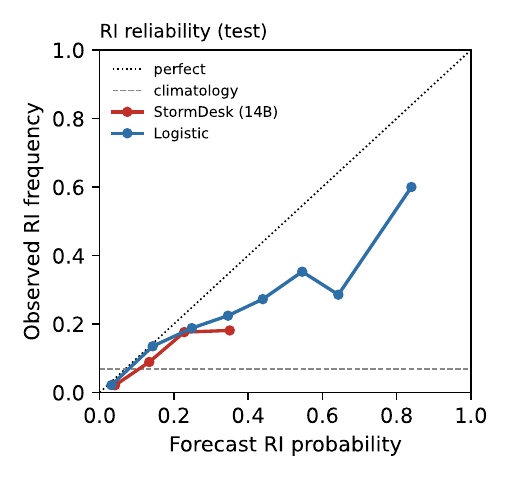}
\caption{RI reliability on the test sample, forecast probability vs.\ observed frequency for office-14B and logistic, with the climatological base rate.}
\label{fig:supp-reliability2}
\end{figure}

Basin-stratified RI at the calibration-frozen thresholds, given as office-14B versus logistic POD/FAR/CSI, reads EP ($n$=274) 0.82/0.79/0.20 vs.\ 0.59/0.64/0.29; NA 0.91/0.82/0.18 vs.\ 0.46/0.87/0.12; WP 0.61/0.82/0.16 vs.\ 0.64/0.72/0.24; SI 0.43/0.87/0.11 vs.\ 0.38/0.83/0.14; SP 0.71/0.79/0.19 vs.\ 0.71/0.74/0.24; and NI 1.00/0.75/0.25 vs.\ 0.33/0.67/0.20. The office runs at higher POD in most basins and the logistic model at higher CSI in EP, WP, SI, and SP; the office's lowest CSI is in the South Indian (SI) basin. The reliability diagram (Figure~\ref{fig:supp-reliability2}) shows both are reasonably calibrated after Platt scaling, with the office over-confident in its highest bin.

\section{E11. Headroom-Recovery Interventions}
Three zero-shot interventions test whether the office fails to use the
headroom because it lacks the information, the license, or the skill.

\paragraph{Gate advice.} The supervised gate's recommended per-member weights
are added to the briefing as a ``learned combiner suggestion'' line; the
office runs its normal contract. On the manifest it scores
68.9/123.0/204.1\,km against the clean office's 71.5/127.4/209.7 (paired
$-2.6/{-}4.4/{-}5.6$\,km, $p_{\mathrm{Holm}}=0.0003$ at 24/48\,h, $0.16$ at
72\,h). The improvement is significant and now matches the hybrid, but
bounded-gate $U_{\text{track}}$ is only $+0.24/{+}0.17/{+}0.28$ ($+0.20/{+}0.14/{+}0.25$ against the unbounded gate); even shown a supervised
recommendation lying inside its own bounds, the office keeps its trust
factors near 1 and adopts it only partially.

\paragraph{Explicit features.} The gate's engineered member features
(implied-motion deviation, speed ratio, displacement, cluster distance per
lead) are rendered into the briefing as a MEMBER TRACK DIAGNOSTICS block, and
the track prompt (\S A) licenses decisive use of the full trust range,
removing the default-to-1 conservatism. On the manifest it scores track
85.1/149.1/232.5\,km, which is $+15.1/{+}25.0/{+}18.8$\,km \emph{worse} than the
hybrid (TOST fails on every margin; paired $p\le0.029$) and
$+13.6/{+}21.7/{+}22.8$\,km worse than the conservative office, while intensity
is essentially unchanged (12.4/16.7/18.4\kt{}). Bounded-gate $U_{\text{track}}$ is
$-3.33/{-}3.87/{-}0.55$ (unbounded $-2.67/{-}3.08/{-}0.49$, all 90\% CIs below zero).

\paragraph{Worked examples.} Additionally, three calibration-season worked
examples (a briefing extract paired with the gate's recommended trust
factors) are prepended to the track call. It scores track
103.1/198.9/282.5\,km ($+33/{+}75/{+}69$ vs.\ hybrid; bounded-gate
$U_{\text{track}}=-7.29/{-}11.57/{-}2.02$, unbounded $-5.8/{-}9.2/{-}1.8$). A behavioral check on the transcripts
shows the model complies with the decisive instruction (median trust 1.05,
but 33\% of factors at or below 0.3 and 39\% at or above 2, with only 1\% of
cases returning all-1 factors), so the damage is mis-directed decisiveness
rather than schema failure; the LLM reproduces the \emph{shape} of the gate's
recommendations without its discrimination. Together with the gate-advice
intervention, the failure is two-sided. Conservative prompting leaves the
proven headroom unused, and decisive prompting turns the same features into
negative skill. The office prompt's default-to-1 conservatism is load-bearing.

\section{F. Free Generation and the Anonymization Control}
\paragraph{Free generation, raw and fixed.} The raw interface (single call, direct absolute coordinates, only sanity clamps; prompt in \S A) yields mean track error 4{,}966/4{,}968/4{,}909\,km and median 253/551/879\,km against a hybrid median of 44/70/106, with 43--45\% of positions landing $>$2{,}000\,km off. The failure is systematic. The model emits \emph{unsigned} coordinates (the briefing renders ``20.9S 33.1E''), for example init $(13.7,-107.9)\to(15.7,+110.1)$, a 14{,}381-km error. Because this is an interface artifact we ran two fixed controls. The schema interface (one sentence stating the signed-decimal convention with an example) cuts the catastrophic fraction to 7.4/8.2/10.0\%, but the agent still trails the hybrid on median track (89/150/244 vs.\ 44/70/106\,km), on the mean (857/990/1155\,km, inflated by the residual blow-ups), and on intensity (12.7/17.6/20.3 vs.\ 12.0/16.5/17.9\kt{}). The delta interface (bearing and distance from the current position instead of absolute coordinates) removes the catastrophe almost entirely (0.0/0.5/3.7\% beyond 2{,}000\,km), but the LLM's own motion forecasts are far worse than weighting the guidance, with median track error 222/457/679\,km (5--6$\times$ the hybrid's) and intensity MAE 13.3/18.3/21.2\kt{}. Even with a corrected interface, direct numeric generation does not match a static combination, so the raw collapse is a failure mode of the paradigm, not only of the prompt. (These controls are reported on their own full-test samples by medians because their catastrophic tails make means uninformative.)

\paragraph{Anonymization.} The briefing header is rewritten from ``STORM $\langle$name$\rangle$ (basin, season); initialized $\langle$timestamp$\rangle$Z'' to ``STORM UNNAMED (basin, season$-$13); initialized $\langle$timestamp$-$13y$\rangle$Z''; all other briefing content is unchanged in form but carries no storm identity. Qwen2.5's training data postdates the 2021--2022 seasons, so the un-anonymized office could in principle recall named storms. On the manifest the anonymized office scores track 70.8/128.5/212.3\,km and intensity 12.4/16.5/18.4\kt{}; TOST declares it equivalent to the original office at every lead and metric, and it is nominally \emph{better} on intensity at every lead. We conclude that the office's skill does not rest on recalling the identity or outcome of specific test-season storms. A residual limitation remains. Anonymization removes names and shifts years but cannot preclude recognition of a famous storm from its trajectory shape and environment alone; the null result bounds the practical impact of any such recognition, but does not rule it out entirely.

\section{G. Equal-Budget Single Agent}
The policy uses one agent and five sequential calls, an initial single-agent call followed by four self-refinement rounds. Each round re-presents the original briefing, the agent's previous JSON, the draft assembled from it (after bounds and hard caps), and the automated physics-check report, exactly the intermediate feedback the office's auditor sees. The total call and token budget, and the information, match the office; only the roles are removed. On the manifest it scores track 71.3/126.3/212.5\,km and intensity MAE 11.8/16.5/18.0\kt{}, with its 24-h MAE significantly \emph{better} than the office's ($-0.75$\kt{}, $p_{\mathrm{Holm}}=0.001$). It is TOST-equivalent to the static prior on every track and intensity margin (\S E5), the only LLM policy for which that holds, and its RI detection recovers the office's level (POD 0.68 vs.\ 0.69, CSI 0.163 vs.\ 0.169, against 0.48 for one call). Iteration over the physics-check feedback, not role decomposition, drives detection; the useful mechanism is bounded iterative adjudication, and the five-role office is an instrumented implementation of it rather than a performance-optimal design. Its residual intensity bias under its own deployed calibration is $+1.1/{+}2.8/{+}3.3$\kt{} (\S J analyzes the audit stage under per-pipeline recalibration).

\section{G2. A Heterogeneous Backbone (Llama-3.1-8B)}
To test whether the findings are Qwen-specific, the full office, the free-generation agent and the no-audit office were re-run with Llama-3.1-8B-Instruct (a different family and tokenizer) on the first 250 test cycles with the identical contract, prompts and evaluation. \emph{Free generation} collapses even more severely than with Qwen, with 82.9/81.9/81.8\% of positions landing $>$2{,}000\,km from the truth (median 3{,}725\,km at 24\,h vs.\ 45\,km for the hybrid); the same unsigned-coordinate failure dominates. Under \emph{transferred} Qwen anchors the bounded office stays on the guidance manifold but is Holm-significantly worse than the hybrid at 48--72\,h ($+17.5/{+}27.9$\,km) and its RI probability over-fires (POD 0.90, FAR 0.90). With Llama's \emph{own} anchors (delta shrinkage refit on its own calibration-season office run of 1{,}378 cycles, plus its own Platt scaling and threshold) the deficit disappears. On $\sim$500 own-calibrated test cycles the office scores track 77.9/143.9/241.9\,km against the hybrid's 76.8/139.0/241.5 ($p=0.76/0.32/0.96$) and intensity 12.2/17.4/20.7 against 12.1/17.7/20.2\kt{} ($p=0.80/0.24/0.035$), no significant difference except a marginal 72-h intensity excess. Its RI probability remains poor after its own calibration (POD 0.66, FAR 0.92, CSI 0.08 at its own frozen threshold), so the RI negative also transfers. In summary, the full ladder (free $\ll$ bounded $\approx$ prior $<$ learned) replicates across model families, and the transferred-anchor deficit is a calibration artifact rather than a family difference, so per-family calibration is a deployment requirement the protocol makes visible.

\section{G3. Automated Audit of Written Discussions}
This is an automated consistency audit, \emph{not} a human forecaster evaluation; the discussions are a released artifact of the testbed, and no usefulness claim is made for them. The protocol samples 200 discussions uniformly from the 14B test run. A larger judge model (Qwen2.5-72B, temperature 0) receives the briefing, the issued forecast numbers and the discussion, and itemizes (i) numeric claims and mismatches against the briefing/forecast, (ii) consistency of the narrative with the issued forecast (motion vs.\ track, intensification wording vs.\ intensity line and RI probability), and (iii) ungrounded factual statements, while a deterministic cross-check independently searches every number in each discussion within the briefing and forecast (tolerance 1 unit, 0.25$^\circ$ for coordinates). Over the 200 discussions (0 judge parse failures) there are 13.1 numeric claims per discussion on average, the claim-level mismatch rate is 9.0\% (44\% of discussions have zero mismatches), 68.5\% are judged fully consistent with the issued forecast (the dominant inconsistency is wording that reflects the specialist's pre-audit intensity rather than the final audited line), and there are 0.42 ungrounded factual statements per discussion (63.5\% have none). Judge verdicts are 43\% clean, 50.5\% minor issues, and 6.5\% major issues. The deterministic cross-check finds 99.4\% of all numbers grounded. The reading is that the discussions are strongly grounded and rarely hallucinate, but about one in three contains an internal inconsistency an operational reviewer would flag; whether they help a forecaster is untested.

\section{H. Run-to-Run Variance and Determinism}
Sampling uses temperature 0.3 with no fixed seed. The full office (14B) was run three times over the \emph{entire} test set (1{,}424 cycles in common after null-retry differences). The across-run range of the \emph{mean} point metrics is 0.3/0.8/1.0\,km for track and 0.2/0.3/0.3\kt{} for intensity MAE at 24/48/72\,h, so the aggregates are very stable. Full-sample RI scores are also stable (POD 0.62--0.68, CSI 0.155--0.175, FAR 0.81--0.83), and every main-text RI conclusion holds in every run. Individual deliberations vary more (median 24-h position spread 6.8\,km, intensity 7.6\kt{}, RI probability 0.10); the office is stochastic per case but stable in aggregate. A full test-set office run at temperature 0 scores track 71.4/126.5/211.2\,km and intensity 12.3/16.6/18.8\kt{} on the manifest sample, within 1.5\,km and 0.3\kt{} of the temperature-0.3 run at every lead and nominally \emph{better} on four of the six point metrics; its RI operating point (POD 0.60, FAR 0.84, CSI 0.15) sits just below the temperature-0.3 across-run band and preserves every conclusion (CSI below the logistic classifier's, detection near two-thirds of events). Temperature 0 is the recommended deterministic setting for exact replication.

\paragraph{Degraded initial conditions.} On the first 400 test cycles, the office was rerun with the initial center shifted by 0.5$^\circ$ (56\,km) in a random direction and the initial intensity raised by 7.5\kt{}. On the manifest cycles among them, track error rises by 0.4--2.6\% and intensity MAE by 3.0--4.7\% across leads, because the forecast stays anchored to the guidance.

\section{H2. A Stronger Intensity Prior}
If the office's intensity adjudication carries case information, it should
survive a stronger prior. We replace the bias-corrected consensus prior with
the post-processed AIWP intensity (\S E8; out-of-fold predictions on the
calibration split so the prior is never fit on its own targets), refit the
office's delta shrinkage on a calibration-season run with that prior, and
re-run the full office on the test set. The refit itself is the first
result. The fitted delta weight collapses to $a=0.11/0.07/0.09$ (against
$a\!\approx\!0.5$ on the weaker consensus prior), and even so the calibrated
delta improves the calibration-season MAE by only 0.02--0.05\kt{}; against a
strong prior, the optimal use of the LLM's correction is to ignore it. The
deployed test result is worse still. The stronger-prior office scores
11.4/14.9/15.5\kt{} on the manifest sample against its own prior's
10.5/13.6/14.8, Holm-significantly \emph{degrading} the prior by
$+0.85/{+}1.25/{+}0.67$\kt{} ($p\le0.02$ at every lead), with the audit stage's
unshrunk adjustments the main residual channel. Track is unchanged, as the
prior replacement touches only intensity. The LLM's intensity adjudication
therefore adds no residual skill once a strong supervised prior is in place;
it subtracts.

\section{I. Case Study of Super Typhoon Noru (2022)}
Initialized 00\,UTC 24 Sep 2022 at 51\kt{}; best track intensified $+87$\kt{} in 24\,h. The bias-corrected consensus prior implied $+6$\kt{}. Verbatim from the office transcript (14B):

\begin{quote}\small
\textbf{Intensity Specialist} (reasoning): ``The environment is highly conducive to intensification, with low shear, warm SSTs, high mid-level RH, and a large potential-intensity headroom. Satellite imagery indicates a cold, symmetric core, supporting further strengthening. Historical analogs suggest a median intensity increase of +18 kt by 24 hours and +30 kt by 48 hours\ldots{} Given these factors, the consensus prior underestimates the storm's potential, especially at longer leads.'' (deltas $+15/{+}25/{+}15$\kt{}, ri24\_prob 0.5).

\textbf{Physics Auditor}: verdict ``revise''; flags all three leads (``overshoots MPI ceiling and exceeds RI under 40 kt shear'', despite 7.4\kt{} shear, 191\kt{} MPI, and zero automated code-audit violations) with adjustments $-10/{-}15/{-}15$\kt{}.

\textbf{Chief}: rejects all three auditor adjustments (\texttt{accept\_adjustments}: \texttt{false} at 24/48/72\,h), leaving the shrunk deterministic forecast intact (63.3/74.5/76.2\kt{}, i.e.\ $+12$\kt{} at 24\,h), keeps ri24\_prob 0.5 (calibrated 0.21, 3$\times$ base rate, above the 0.14 warning threshold), and issues a discussion recording the RI risk.
\end{quote}

The office's deterministic 24-h forecast ($+12$\kt{}) still verifies far below the event, which no system in the pool reaches, but the office flagged the risk and the transcript makes the reasoning auditable (main Figure~8). The logistic classifier still has the higher RI skill overall (\S D); the case illustrates auditability, not superiority.

\begin{figure}[t]
\centering
\includegraphics[width=0.98\columnwidth]{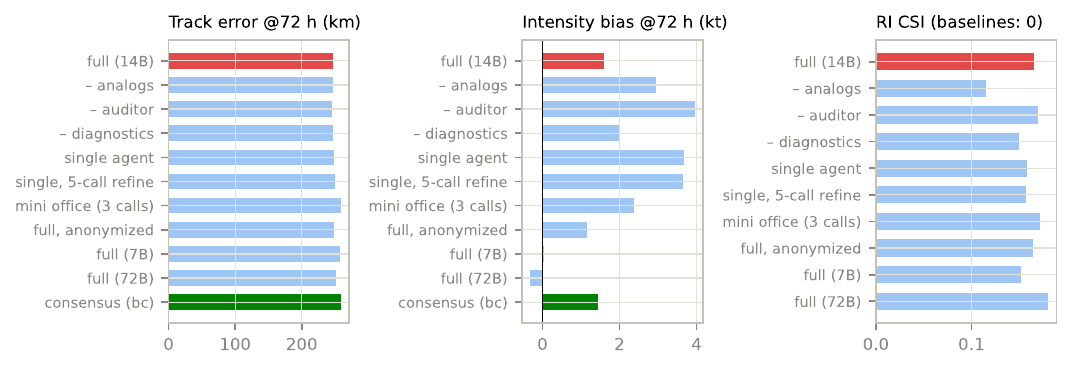}
\caption{Component ablations and backbone scale (test seasons). Track error is flat across office variants, since the bounded anchors make the mean-error floor robust, while RI skill isolates analogs, diagnostics and deliberation structure. (The intensity-bias panel is under a \emph{shared} calibration; \S J gives the per-pipeline recalibrated analysis of the audit stage.)}
\label{fig:supp-ablation}
\end{figure}

\section{J. Behavior and Identification Details}
\paragraph{Member vetting.} Per-member mean trust factors on test (14B) are Pangu 1.00, FengWu 0.98, AIWP-consensus 1.00, GRU 0.68, Transformer 0.66, and CLIPER 0.72; sequence and statistical members are discounted in 61--76\% of cycles. The Spearman correlation of per-case trust with realized member track error is $-0.33/{-}0.41/{-}0.44$ (all $p<10^{-10}$). This vetting is genuine but, as \S E4 shows, exploits far less of the case signal than the supervised gate given identical inputs. Specialist deltas correlate with the truth-minus-prior residual at $r=0.20/0.18/0.15$, with a test-set regression slope of 0.17--0.21, below the calibration-fitted shrinkage $a=0.44$--$0.50$.

\paragraph{Audit-stage identification.} The auditor proposes at least one fix in 98.5\% of cycles; the chief accepts 84\%; mean absolute accepted adjustment 6.8\kt{}. Under a \emph{shared} office calibration the no-audit pipeline shows a $+2.6/{+}3.9/{+}3.5$\kt{} bias that the audited office removes, an apparent bias-containment effect. That comparison is confounded, because different output distributions require their own calibrations. We therefore reconstruct every pipeline by replay from the full-office transcripts (which record the prior, the specialist delta, the auditor's per-lead adjustments and the chief's acceptances) and refit each pipeline's own affine shrinkage $a_\ell,b_\ell$ on the calibration season (the no-audit refit reproduces the deployed \texttt{office\_calibration.json}, 0.50/0.50/0.44, confirming the replay; the replay applies the $[15,185]$ clamp only, see section ``The Analysis Manifest''). Independently recalibrated, on the manifest sample, the no-audit draft attains \emph{lower} MAE (12.0/16.8/18.2\kt{}) than the audited office (13.3/17.7/18.8), a per-lead affine recalibration of the draft is better still (11.7/16.1/17.0), and a learned auditor on the same diagnostics is best (11.3/15.0/15.9; \S E8). The audit adjustment's case-wise skill is absent. Its correlation with the truth-minus-draft residual is $r=0.06/0.01/{-}0.03$, its sign accuracy is 0.59/0.58/0.53 (near the chance level given the mostly-positive marginal), and permuting the adjustments across cases barely changes the MAE (13.5/18.1/19.3\kt{}); the audit's measurable effect is a lead-dependent offset, reproducible and improved upon by recalibration. The apparent bias reduction under shared calibration is therefore a calibration artifact, not case-specific auditing. (The auditor may still aid the qualitative discussion and the RI framing, which we do not quantify.)

\paragraph{Nudge (net-negative).} The Track Specialist exercises its $\le$60\,km displacement in 80/104/170 cycles (5.6/7.3/11.9\%), median magnitude 20/30/30\,km; on the cycles where it is used it \emph{increases} track error by $+2.9/{+}3.7/{+}3.9$\,km on average (median $+3.9/{+}5.7/{+}4.9$), helping in only 38/40/46\%. Unlike trust reweighting (anchored to members), the nudge is a small free-generation channel and shows the same failure signature in miniature; a deployed contract should drop it.

\section{K. Reproducibility Statement}
All data sources are public (IBTrACS v04r00, ERA5, GridSat-B1, the released Pangu-Weather and FengWu weights, and the released Qwen2.5, Llama-3.1, and \texttt{gpt-oss-120b} checkpoints). The public repository (\url{https://github.com/USTC-AI4EEE/StormDesk}) contains the full pipeline (case construction, AIWP rollouts and tracking, feature extraction, baselines and calibration, the office and every LLM policy variant, all reference policies, verification with the analysis manifest, bootstrap, TOST and Holm, and figure/table generators), the exact prompts (\S A), the worked examples, and the run manifests. Model identifiers are \texttt{Qwen2.5-7B-Instruct}, \texttt{Qwen2.5-14B-Instruct} (bf16 and 4-bit AWQ), \texttt{Qwen2.5-72B-Instruct} (bf16 and 4-bit AWQ), \texttt{Llama-3.1-8B-Instruct}, and \texttt{gpt-oss-120b}, served with vLLM through an OpenAI-compatible API at temperature 0.3 (temperature-0 replication in \S H). Sampling is unseeded, and \S H quantifies run-to-run variance. Total compute is $\approx$60 GPU-hours for guidance plus $\approx$35 GPU-hours for all LLM policy and LoRA runs on 96-GB GPUs; the reference policies, rule correctors, and all statistics are CPU-negligible.

\section{L. Additional Controls: Precision, Reasoning Backbone, LoRA Fine-Tuning, and Per-Season Replication}

\paragraph{L.1 Precision and scale controls.}
To test whether 4-bit quantization confounded the 72B-vs-14B comparison, we evaluated \texttt{Qwen2.5-14B-Instruct-AWQ} (4-bit) and \texttt{Qwen2.5-72B-Instruct} (16-bit bf16, tensor parallel 2) under the identical office code, prompts, contract, and frozen 14B anchors ($a=0.50/0.50/0.44$, matching the original 7B/14B/72B-AWQ runs). On the manifest, 72B bf16 minus 72B AWQ is $-0.1$ $[-0.9,+0.7]$ / $-0.7$ $[-1.8,+0.4]$ / $+1.0$ $[-0.9,+2.9]$\,km on track and $-0.23/{+}0.43/{+}0.10$\kt{} on intensity; 14B AWQ minus 14B bf16 is $-0.2/{+}1.6/{+}6.0$\,km on track and $-0.21/{+}0.07/{-}0.46$\kt{} on intensity. At matched precision, 72B does not beat 14B ($+2.0/{+}2.7/{+}6.4$\,km in bf16; $+2.2/{+}1.9/{-}0.6$\,km in 4-bit AWQ), and every precision/size combination trails the supervised gate by $+7.0$ to $+40.4$\,km (all 90\% CIs $>0$). On the expanded homogeneous RI sample ($n=1401$, 97 events; calibration-frozen Platt and threshold 0.14), CSI is 0.188 (72B bf16), 0.180 (72B AWQ), 0.168 (\texttt{gpt-oss-120b}), 0.166 (14B bf16), and 0.147 (14B AWQ), all below logistic regression (0.204, PR-AUC 0.276).

\paragraph{L.2 Reasoning backbone (\texttt{gpt-oss-120b}).}
We ran the unchanged office with \texttt{gpt-oss-120b} (temperature 0.3, \texttt{max\_tokens} 6000, default reasoning effort, frozen 14B intensity anchors transferred). Track error rises to 85.0/150.8/243.7\,km, worse than the static prior by $+15.0/{+}26.7/{+}30.0$\,km ($p\le 0.008$) and worse than 14B office by $+13.5/{+}23.4/{+}34.0$\,km ($p<0.001$). It uses the optional track nudge at some lead in 1{,}146 of 1{,}431 cycles (80.1\%, against 171 of 1{,}429, or 12.0\%, for 14B); re-assembling its trust factors with nudges stripped still yields 78.1/144.9/238.3\,km ($+8.0/{+}20.8/{+}24.6$\,km worse than the prior, all 90\% CIs $>0$). Intensity MAE is 12.3/16.4/18.0\kt{}, within 0.5\kt{} of 14B and worse than the supervised gate by $+1.41/{+}1.20/{+}0.92$\kt{} (all 90\% CIs $>0$).

\paragraph{L.3 LoRA fine-tuning of the Track Specialist.}
To test whether the zero-shot failure reflects text representation or lack of supervision, we fine-tuned \texttt{Qwen2.5-14B-Instruct} with LoRA ($r=16$, $\alpha=32$, dropout $0.05$, all seven attention and MLP projections \texttt{q/k/v/o/gate/up/down\_proj}; AdamW $\text{lr}=10^{-4}$, cosine schedule with 5\% warmup, gradient accumulation 8, max length 6{,}144, loss on assistant JSON tokens only) for 2 epochs on $1{,}378$ cycles from 2018--2020. Training targets are the supervised gate's out-of-fold bounded trust factors clipped to $[0.25,4]$ for all three leads, generated from the feature matrix without using test truth (an earlier target set that dropped the 48/72-h targets of dissipating storms, about 26\% of calibration cycles, was abandoned after 222 test cycles and is unused). At test time, the model runs track-only with the identical \texttt{TRACK\_SYSTEM} prompt, tool briefing, and contract assembly (no nudge), compared against the base zero-shot 14B under the identical track-only call. On the manifest, epoch 2 (pre-designated final checkpoint) attains 65.3/115.9/180.6\,km: $-4.8/{-}8.2/{-}33.1$\,km vs.\ static prior ($p\le 0.035$), $-4.8/{-}10.3/{-}27.7$\,km vs.\ identical-input zero-shot 14B (70.1/126.2/208.2\,km, $p\le 0.014$), $-0.6/{-}1.0/{-}17.0$\,km vs.\ basin static table (72\,h $p=0.035$), and $-0.2/{-}1.7/{+}1.0$\,km vs.\ the bounded gate ($p\ge 0.44$, TOST-equivalent at every lead; $+0.9/0.0/{+}4.8$\,km vs.\ unbounded gate). Epoch 1 is under-trained yet already positive at every lead (68.7/117.4/197.4\,km; $-16.3$\,km vs.\ prior at 72\,h, $p=0.002$). Per-case LoRA trust factors correlate $r=0.691/0.767/0.779$ with the bounded-gate ceiling factors across the five primary members ($r=0.761/0.810/0.815$ across all six members). Feeding the gate's bounded factors directly into the office's track assembly (\texttt{gate\_trust\_ceiling}) scores 65.4/117.2/181.1\,km (83--86\% of the unbounded gate's gain), confirming the contract's expressivity.

\paragraph{L.4 Per-season replication (2021 vs.\ 2022).}
Splitting the manifest by season confirms that each test season replicates the negative result independently. For 14B office minus the unbounded gate: in 2021 ($n=733/645/540$), track differences are $+9.1$ $[4.7,14.5]$ / $+14.0$ $[6.3,23.7]$ / $+38.9$ $[17.6,65.6]$\,km and intensity differences are $+1.68$ $[1.12,2.19]$ / $+1.69$ $[1.08,2.29]$ / $+1.34$ $[0.46,2.24]$\kt{}; in 2022 ($n=549/457/367$), track differences are $+4.5$ $[1.7,7.7]$ / $+7.7$ $[1.5,14.8]$ / $+26.7$ $[7.5,51.0]$\,km and intensity differences are $+1.59$ $[1.00,2.14]$ / $+1.52$ $[0.71,2.32]$ / $+1.50$ $[0.63,2.48]$\kt{}. Against the bounded gate, track differences are $+7.6/{+}12.3/{+}34.5$\,km in 2021 and $+3.8/{+}6.2/{+}23.7$\,km in 2022 (all 90\% CIs strictly $>0$).

\end{document}